%% file: arxiv.tex
\documentclass{article}
\PassOptionsToPackage{table}{xcolor}
\usepackage{iclr2027_conference,times}

\input{math_commands.tex}

\usepackage[utf8]{inputenc}
\usepackage[T1]{fontenc}

\usepackage[table]{xcolor}
\definecolor{citecolor}{HTML}{0071bc}

\usepackage[
  pagebackref=true,
  breaklinks=true,
  colorlinks,
  citecolor=citecolor,
  linkcolor=black,
  bookmarks=false
]{hyperref}
\usepackage{url}

\usepackage{booktabs}
\usepackage{amsfonts}
\usepackage{microtype}
\usepackage{amsmath}
\usepackage{amssymb}
\usepackage{float}
\usepackage{wrapfig}
\usepackage{graphicx}
\usepackage{cleveref}
\usepackage{enumitem}
\usepackage{hyperref}

\newcommand{\method}{\textbf{\textsc{Dola}}}

\definecolor{phorange}{HTML}{E07000}

\title{Latent Action Representation Learning \\from Delta Observations}

\author{Zichen Jeff Cui$^{1*}$ \quad Gaoyue Zhou$^{1,2*}$ \quad Pierrick Rugery$^{1}$ \quad Hengkai Pan$^{3}$ \quad Bowen Tan$^{1}$ \\
\bf Yann LeCun$^{1,2}$ \quad Lerrel Pinto$^{1}$ \\[3pt]
\normalfont $^{1}$New York University \quad $^{2}$AMI Labs \quad $^{3}$Princeton University \\
\normalfont \texttt{jeff.cui@nyu.edu}
}

\iclrfinalcopy
\begin{document}

\maketitle
\lhead{Preprint.}
\begingroup\renewcommand{\thefootnote}{$*$}\footnotetext{Equal contribution.}\endgroup

\begin{abstract}
Latent action models aim to learn action representations from video, enabling visuomotor learning beyond action-labeled demonstrations. Since actions cause state changes, their representations should reflect the visual changes they produce. We present \method{} (Delta-Observation Latent Actions), which builds this prior into a jointly learned visual encoder and inverse dynamics model: latent actions are constructed from differences between consecutive observation embeddings, with autoregressive forward prediction and action grounding shaping the representation. We then evaluate latent action models as action representation learners using two standard measures: linear probing of frozen representations, and downstream task performance of policies trained in latent action space. On simulated benchmarks, \method{} achieves the lowest linear probe error on three manipulation benchmarks, and strong downstream policy performance across all four environments, using less than 7\% of the parameters of the strongest baseline. Trained on unpaired demonstrations from two robot embodiments, \method{} learns shared action structure that supports cross-embodiment transfer. On a real Franka arm, a single model trained on random task-agnostic calibration data enables zero-shot execution of generated video plans across diverse manipulation tasks, including language-conditioned object pickup in clutter. Videos are available at \url{https://dola-ssl.github.io}.
\end{abstract}

\input{introduction}

\input{method}

\input{experiments}

\input{related_works}

\input{conclusion}

\subsection*{Acknowledgments}
We would like to thank Alex Jiang, Hanjung Kim, Irmak Güzey, Kevin Wu, and Nikhil Bhattasali for their valuable discussion and feedback. This work was supported by AFOSR under grant FA95502310139, the Institute of Information \& Communications Technology Planning \& Evaluation (IITP) with a grant funded by the Ministry of Science and ICT (MSIT) of the Republic of Korea in connection with the Global AI Frontier Lab International Collaborative Research Agreement (No. RS-2024-00469482 \& RS-2024-00509279), Honda, Hyundai, NSF award 2339096 and ONR awards N00014-21-1-2758 and N00014-22-1-2773. LP is supported by the Packard Fellowship and Sloan Fellowship.

\subsection*{AI use statement}

We used large language models to help refine wording and improve grammar. All technical claims, experimental results, and conclusions were written, checked, and approved by the authors.

\subsection*{Ethics statement}
Our work studies latent action learning for robot control. While it may improve data efficiency, deploying learned action representations on physical robots can introduce safety risks due to prediction or execution errors. Our real-robot experiments are conducted in controlled settings, and broader deployment would require appropriate safety safeguards.

\bibliography{references}
\bibliographystyle{iclr2027_conference}

\clearpage

\input{appendix}

\end{document}

%% file: math_commands.tex
\usepackage{amsmath,amsfonts,bm}

\def\eqref#1{equation~\ref{#1}}

\def\1{\bm{1}}

\DeclareMathAlphabet{\mathsfit}{\encodingdefault}{\sfdefault}{m}{sl}
\SetMathAlphabet{\mathsfit}{bold}{\encodingdefault}{\sfdefault}{bx}{n}

%% file: introduction.tex
\section{Introduction}
\label{sec:introduction}
A scale explosion is underway in robotics. In the last two years, the amount of collected robot data grew by five orders of magnitude, from several hours to hundreds of thousands of hours ~\citep{open_x_embodiment_rt_x_2023,bjorck2025gr00t,black2024pi0,generalist2026gen1,team2025gemini}, and remains five orders of magnitude smaller than Internet-scale videos available in the petabytes. These videos contain only visual observations and no action labels telling robots exactly how to move. Latent action models (LAMs) ~\citep{bruce2024genie,ye2024latent,gao2025adaworld,gao2026dreamdojo,zhang2025latent,routray2025vipra,chen2025moto,schmidt2023learning,klepach2026object} aim to solve this problem by extracting an action representation from actionless videos.

What should a latent action represent? What exactly is an action? One view, rooted in neuroscience, is that an action is whatever causes the next observation given the current one. In other words, actions can be inferred from the sensory change they produce~\citep{held1963movement,prinz1997perception,o2001sensorimotor}. This view directly motivates the prevalent recipe for latent action models. Concretely, latent action models (LAMs) train an inverse dynamics model (IDM) that maps a pair of observations $(o_t, o_{t+1})$ to a bottlenecked latent $z_t$, jointly with a forward dynamics model (FDM) that predicts the next observation $o_{t+1}$ given $(o_t, z_t)$, reconstructing in raw pixel space ~\citep{schmidt2023learning,ye2024latent,gao2026dreamdojo} or JEPA-style ~\citep{assran2023self,cui2024dynamo,assran2025v} in the observation embedding space.

\begin{figure}[t]
  \centering
  \includegraphics[width=\linewidth]{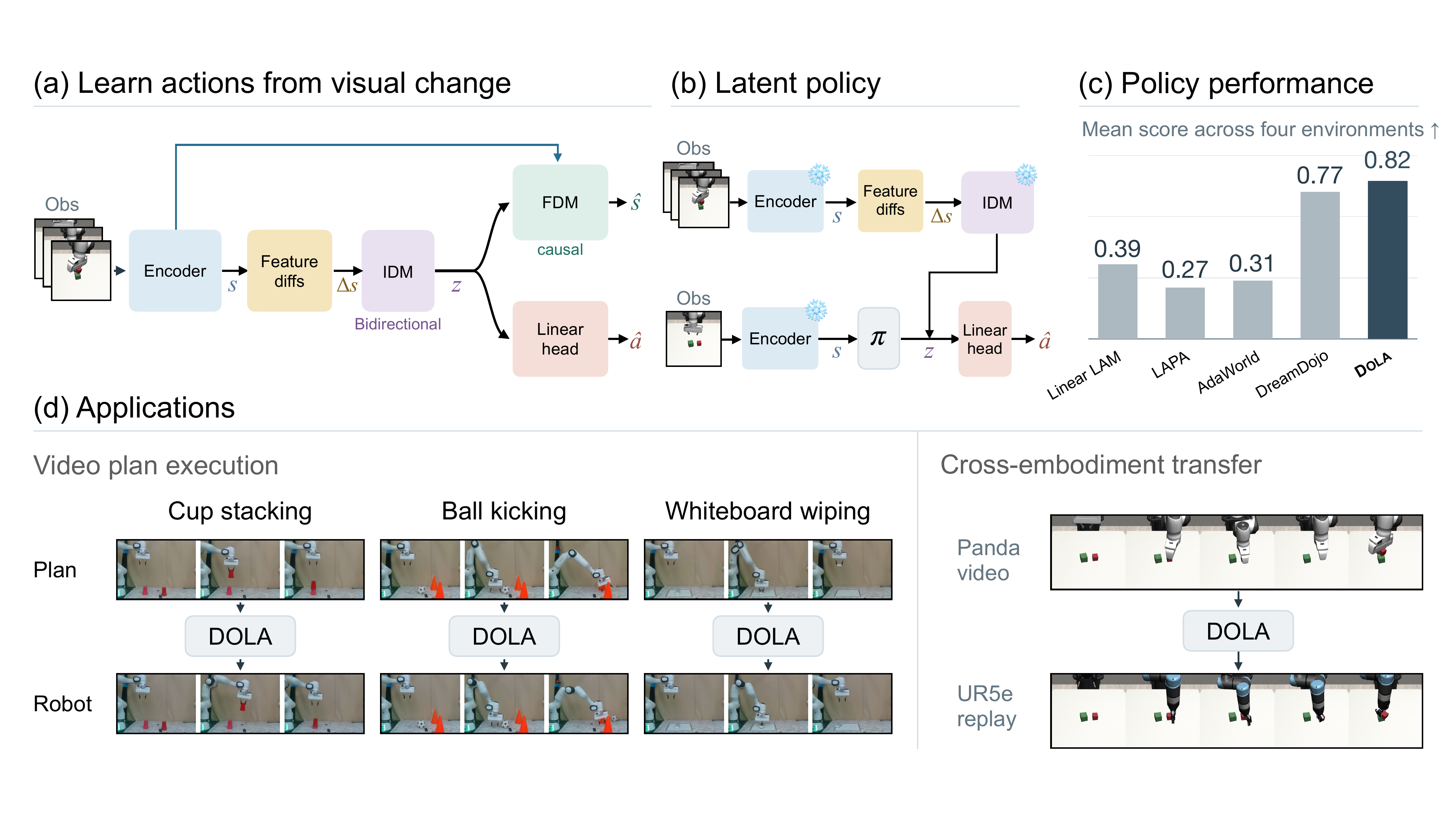}
  \vspace{-1.5em}
  \caption{(a) \method{} learns a latent action model from actionless video by encoding consecutive observations, forming delta observation embeddings, and mapping them to latent actions with an inverse dynamics model. (b) The visual encoder and inverse dynamics model are frozen for downstream latent policy learning. (c) \method{} achieves strong downstream latent policy performance across environments. (d) \method{} enables zero-shot execution of generated video plans and cross-embodiment transfer by decoding shared latent actions across different robot embodiments.}
  \vspace{-1em}
  \label{fig:teaser}
\end{figure}

The premise of representation learning for visuomotor control is that good visual embeddings reflect environment states ~\citep{majumdar2023we,xiao2022masked,grill2020bootstrap,he2020momentum,cui2024dynamo,sermanet2018time,karamcheti2023language,shang2024theia,wang2025ver}. By the same logic, good latent action embeddings should reflect agent actions. Since actions cause state changes, ground-truth actions should be correlated with state deltas. Therefore, latent action embeddings should correlate with visual embedding deltas. Existing methods hope this correspondence emerges from bottlenecked reconstruction.

In this work, we present \method{} (Delta-Observation Latent Actions), a JEPA-style~\citep{lecun2022path} method that builds the delta-embedding prior directly into the model (\Cref{fig:teaser}). The IDM constructs latent actions from observation feature differences, jointly learning the visual encoder, while a causal FDM predicts future embeddings autoregressively. Since visual changes also reflect other agents, object dynamics, and camera motion, observation-only training does not guarantee alignment with the agent's actions~\citep{nikulin2025latent, liang2025clam, zhang2025latent}. Following this established practice, \method{} jointly grounds its latents with limited ground-truth action supervision.

To demonstrate the effectiveness of \method{}, we evaluate our action representation on four simulated environments, and a real Franka arm. Our main findings are summarized below:

\begin{enumerate}
\item We introduce \method{}, a JEPA-style LAM that explicitly encodes visual change into the inverse dynamics model, and a unified protocol that evaluates latent actions by linear probing and downstream policy learning with a fixed ground-truth action budget.
\item \method{} achieves the lowest linear probe error on three of the four sim benchmarks (\Cref{table:linear_probe_main}) and the strongest latent policy performance (\Cref{table:latent_policy_success}), at a fraction of the size of prior LAMs.
\item \method{} enables the transfer of cross-embodiment actions through a shared latent action space learned from unpaired data across two different robots (\Cref{sec:cross_embodiment}).
\item \method{} enables executing zero-shot video plans from an off-the-shelf video generator on a real Franka robot, using task-agnostic random calibration data (\Cref{sec:video_planning}).
\item We ablate each component of \method{} and report its performance impact.
\end{enumerate}

All of our datasets and training and evaluation code will be made publicly available. Videos are available at \url{https://dola-ssl.github.io}.

%% file: method.tex
\section{Method}

\begin{figure}[t]
  \centering
  \includegraphics[width=\linewidth]{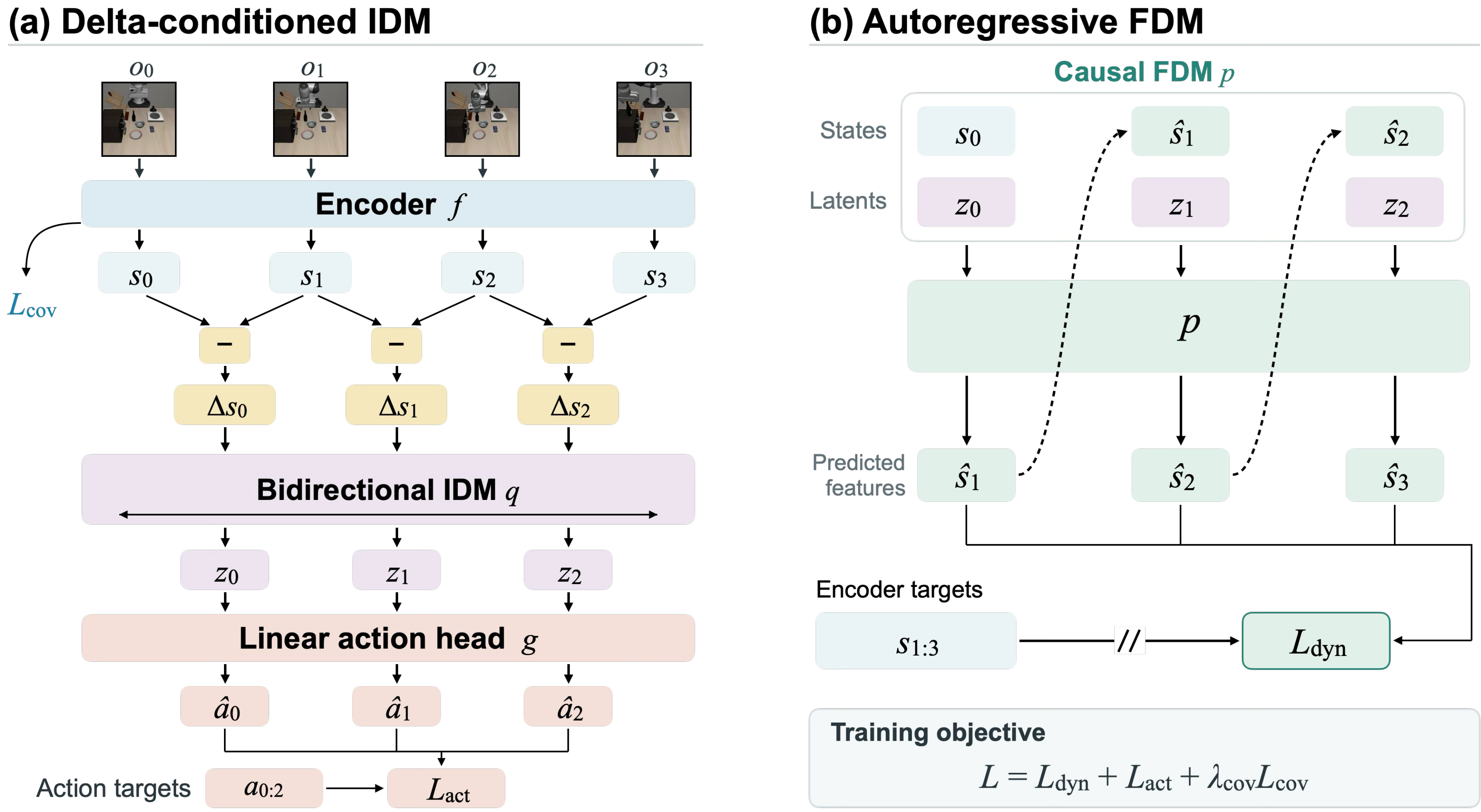}
  \vspace{-1.2em}
  \caption{\method{} jointly learns a visual encoder, a delta-conditioned inverse dynamics model, an action head, and a forward dynamics model. The latent action is constructed from observation embedding differences and trained with forward prediction, action grounding, and covariance regularization.}
  \vspace{-1em}
  \label{fig:method}
\end{figure}

Building on the principle that an action is characterized by its effect on the environment, \method{} constrains the latent action to be a function of the visual change by construction. 
Given a sequence of raw visual observations $(o_1, \ldots, o_T)$, we jointly train a visual encoder $f: o_t \mapsto s_t$, a latent inverse dynamics model $q: \Delta s_{t:t+h-1} \mapsto z_{t:t+h-1}$, and a forward dynamics model $p: (s_{t:t+h-1}, z_{t:t+h-1}) \mapsto {s}_{t+1:t+h}$ on the visual observations. An action head $g: z_t \mapsto a_t$ learns to map from latent actions to ground-truth actions when such labels are available. The architecture is illustrated in \Cref{fig:method}.

\subsection{Latent action from delta observation embeddings}
\label{sec:method:idm}
\method{} is agnostic to encoder architecture. For simplicity, we use a randomly initialized ResNet-34.

Given an observation window $o_{t:t+h}$, the encoder produces per-frame embeddings $s_i = f(o_i)$. The IDM consumes the temporal difference of consecutive embeddings and projects it to a latent action:
\begin{equation}
  \Delta s_t = s_{t+1} - s_t; \quad z_{t:t+h-1} = q(\Delta s_{t:t+h-1})
  \label{eq:idm}
\end{equation}
Operating on embedding differences biases $z_i$ towards visual change and reduces linearly decodable information about absolute state (\Cref{sec:state_leakage_appendix}). We instantiate $q$ as a bidirectional transformer as we find that allowing $q$ to attend to the whole context improves performance. At test time, we infer overlapping windows and take a mean over all predictions for each $t$ for temporal aggregation.

\subsection{Forward dynamics in embedding space}
\label{sec:method:fdm}

The FDM is a causal transformer predicting future embeddings from past embeddings and latents:
\begin{equation}
  \hat{s}_{t+1:t+h} \;=\; p\!\left(s_{t:t+h-1},\; z_{t:t+h-1}\right)
  \label{eq:fdm}
\end{equation}

During training, the FDM is given $s_t$ and $z_{t:t+h-1}$ and reconstructs $s_{t+1:t+h}$ autoregressively. To prevent representation collapse to a trivial constant, we follow a SimSiam-style construction ~\citep{chen2021exploring} and have the dynamics loss
\begin{equation}
  \mathcal{L}_{\text{dyn}} \;=\; \textrm{MSE}(\hat{s}, \mathrm{sg}[s]).
  \label{eq:ldyn}
\end{equation}
where the prediction target is $\mathrm{sg}[s_{t+1:t+h}]$; $\mathrm{sg}[\cdot]$ is the stop-gradient operator.

We find that the full $h$-step autoregressive rollout improves the action representation performance over one-step teacher forcing (see Table~\ref{tab:ablation}). We apply covariance regularization on the minibatch of encoder features following ~\citep{bardes2021vicreg, cui2024dynamo}. When ground-truth actions $a_t$ are available, an action head $g$ maps latents to ground-truth actions with an MSE loss $\mathcal{L}_\text{act}$; when no action labels are available, $\mathcal{L}_\text{act} = 0$.

\label{sec:method:objective}

All four components are trained jointly end-to-end with a single objective: 
\begin{equation}
  \mathcal{L} \;=\; \mathcal{L}_{\text{dyn}} + \mathcal{L}_\text{act} + \lambda_{\text{cov}} \mathcal{L}_{\text{cov}}
  \label{eq:total}
\end{equation}
with $\lambda_{\text{cov}} = 0.01$ across all settings. We set $h=8$ for all runs by default. Optimizer, learning rate schedule, and per-environment dimensions are reported in Appendix~\ref{appdx:sec:hyperparams}.

%% file: experiments.tex
\section{Experiments}
\label{sec:experiments}

A latent action model is, in its essence, an action representation learner. The IDM is a representation function, and $z_t$ is the representation. We therefore evaluate it with the standard toolkit of representation learning, and report two numbers:

\begin{itemize}[leftmargin=1em, label={}]
\item \textbf{Linear probe MSE}. We probe inferred $z_t$ against ground-truth $a_t$ on held-out validation trajectories. A high-quality latent action representation must preserve sufficient information to accurately recover the underlying ground-truth actions.
\item \textbf{Downstream task performance}. We train a downstream latent policy on latent actions inferred from video observations, and compare with an oracle policy trained on ground-truth actions.
\end{itemize}

\paragraph{Environments}
\label{sec:environments_datasets}

We evaluate LAMs across four simulated environments (\Cref{fig:all_envs}) spanning manipulation and navigation: Push-T, LIBERO, MimicGen, and VizDoom. See Appendix~\ref{appdx: environment_details} for full details.

\begin{itemize}[leftmargin=1em, label={}]
\item \textbf{Push-T} \citep{Chi2023DiffusionPV}: Pushing a T-block into a fixed goal area (206 expert demonstrations).

\item \textbf{LIBERO 90/10} \citep{liu2023libero}: We evaluate held-out task transfer on the LIBERO 100 benchmark, training on 90 tasks and evaluating on 10 unseen tasks (50 demonstrations per task).

\item \textbf{MimicGen Stack} \citep{mandlekar2023mimicgen}: We use the Stack task in MimicGen with the UR5e embodiment, in which the robot stacks two blocks (1\,000 demonstrations).

\item \textbf{VizDoom} \citep{wydmuch2018vizdoom}: We use the ``My Way Home'' task, in which an agent navigates to a fixed goal from random starts (1\,000 demonstrations).
\end{itemize}

For LIBERO 90/10, all LAMs are trained on the full LIBERO 90 dataset observations and ground-truth actions, and evaluated on the full LIBERO 10 dataset as the held-out validation split. For Push-T, MimicGen Stack, and VizDoom, 5\% of all episodes are held out as the validation split; the rest are for training: 90\% are observations only, and 5\% have ground-truth actions.

\begin{figure}[t]
    \centering
    \includegraphics[width=0.7\linewidth]{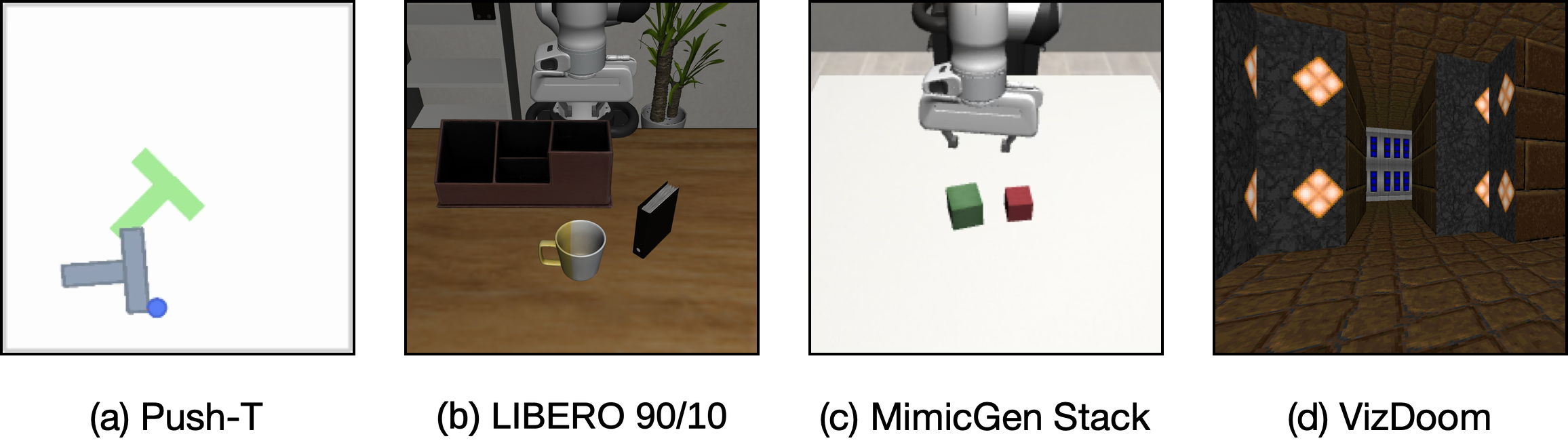}
    \vspace{-1em}
    \caption{We evaluate \method{} on four simulated benchmarks.}
    \vspace{-1em}
    \label{fig:all_envs}
\end{figure}

\paragraph{Baselines}
\label{sec:baselines}

We compare \method{} with eight representative LAM baselines. We fix the latent action dimension to 128 across all methods to avoid confounding evaluation results with representation capacity. For action grounding, we attach a linear action head to each LAM to predict ground-truth actions. Additional architecture and implementation details are provided in \Cref{sec:baseline_details_appendix,appdx:sec:hyperparams}.

\begin{itemize}[leftmargin=1em, label={}]

\item \textbf{LAPA}: VQVAE on pairs of consecutive video frames from \citep{ye2024latent}. We use the post-quantization codebook entry as the latent action representation. We attach a linear action head to the concatenated pre-quantization latent tokens for grounding.

\item \textbf{AdaWorld}: spatiotemporal VAE reconstructing future frame from \citep{gao2025adaworld}. We use its continuous bottleneck as the latent action representation. We attach a linear action head to the posterior mean of this bottleneck for grounding.

\item \textbf{DreamDojo} \citep{gao2026dreamdojo}: we evaluate its LAM and use its continuous bottleneck as the latent action representation. We attach a linear action head to the posterior mean for grounding.

\item \textbf{Linear LAM}~\citep{zhang2025latent}: a minimal LAM baseline with linear model components. We attach a linear action head to the latent following the paper.

\item \textbf{Moto}~\citep{chen2025moto}: VQ latent motion tokenizer on frame pairs with frozen ViT encoder. We use the quantized tokens as the latent action and attach a linear action head for grounding.

\item \textbf{villa-X}~\citep{chen2026villa}: VQ-based LAM with spatiotemporal IDM over frames. We use its latent action output and attach a linear action head for grounding.

\item \textbf{CoMo}~\citep{yang2026learning}: continuous LAM with frozen MAE encoder features and feature differences as input. We use its latent action and attach a linear action head for grounding.

\item \textbf{DiLA}~\citep{zhang2026dila}: continuous LAM on frozen DINOv2 features that disentangles structure from content. We use its latent action and attach a linear action head for grounding.

\item \textbf{Mean baseline}: MSE of predicting the mean of all validation actions (or effectively, validation set variance). On our normalized datasets, this metric will be close to $1.0$.

\end{itemize}

Our experiments are designed to answer the following key questions:

\begin{itemize}[noitemsep]
    \item Do latent action models learn decodable actions without grounding?
    \item How well does \method{} learn an action representation?
    \item Do \method{} latents enable downstream latent policy learning?
    \item What information is captured in \method{}'s latent space, and 
    do latent actions learned across different embodiments map to a 
    shared representation?
    \item Do \method{} latents generalize to novel tasks in both 
    simulated and real-world environments?
    \item How does each component of \method{} affect the quality 
    of the learned representations?
\end{itemize}

\subsection{Do LAMs learn decodable actions without grounding?}
\label{sec:lam_grounding}
We first ask whether LAMs learn latent actions that are decodable without action grounding during training. We train all methods on Push-T with no ground-truth action supervision and evaluate the resulting latent representations using linear probing. As shown in Table~\ref{tab:pusht_zero_grounding}, every method has linear probe error close to the mean-action baseline: a linear probe on the learned latents does little better than always predicting the average action. This is expected: the observation-only objectives constrain the latent actions only up to reparameterization. Any invertible transformation of $z$ explains the observed transitions as well as the true actions do, so the objective contains nothing that favors a representation aligned with the environment's action space. A small amount of action supervision is therefore needed to ground the learned latent actions. For all remaining experiments, we follow prior work~\citep{nikulin2025latent, zhang2025latent} and train with a limited amount of action grounding.

\input{tables/pusht_zero_grounding}

\subsection{How well does \method{} learn an action representation?}
\label{sec:lam_comparison}

\label{sec:linear_probing}

As shown in Table \ref{table:linear_probe_main}, \method{} achieves the lowest linear probe error on three of the four simulated environments. On Push-T, LIBERO 90/10, and MimicGen Stack, \method{} outperforms DreamDojo with 7\% of the parameter count (47M vs 710M), demonstrating the effectiveness of the delta-observation inductive bias.

\input{tables/linear_probe_main}

\subsection{Latent Policy Evaluations}
\label{sec:latent_policy}
We evaluate whether the learned latent actions support downstream behavioral cloning. For each method, we freeze the trained LAM, infer latent actions from demonstration videos, and train a policy to predict them. On Push-T, MimicGen Stack, and VizDoom, policy training uses the corresponding training demonstrations. On LIBERO 90/10, the LAM is trained on LIBERO 90, while the policy is trained on latent actions inferred from LIBERO 10 videos. For all methods, we freeze the LAM after pretraining and refit the linear action head by ordinary least squares using the same ground-truth action labels available during LAM training, then use it to decode latent action predictions.

We follow the VQ-BeT~\citep{lee2024behavior} training setup of \cite{zhou2026patchpolicyefficientembodied}, using identical policy hyperparameters across all methods within each environment. All policies use global features from the same frozen DynaMo-pretrained~\citep{cui2024dynamo} ResNet-34 encoder. We also evaluate with WebSSL~\citep{fan2025scaling} CLS features, a strong representation identified in the same study, and observe broadly consistent trends (\Cref{sec:webssl_appendix}). The oracle uses the same setup and demonstrations but predicts ground-truth actions directly. We report mean final target coverage for Push-T and success rate for the other environments, selecting the best checkpoint in each run and reporting the performance and standard deviation across three seeds. Table~\ref{table:latent_policy_success} shows that \method{} recovers much of the oracle policy's performance and is competitive with DreamDojo at less than 10\% of its model size. \method{} also outperforms DreamDojo when a single LAM is trained on four tasks per environment (\Cref{sec:multitask_appendix}).

\input{tables/latent_policy_main}

\subsection{Cross-embodiment Latent Action Learning} 
\label{sec:cross_embodiment} 
A useful latent action representation should capture transition structure that is shared across robot embodiments. We evaluate whether \method{} learns a latent action space jointly across embodiments while using only lightweight embodiment-specific action decoders. 

We use the MimicGen Stack task with two embodiments: a 7-DoF Franka Panda arm, and a 6-DoF UR5e arm. Demonstrations are collected separately for each embodiment (no paired data). Actions are embodiment-normalized joint velocity commands. We train a shared \method{} model on both demonstration sets, grounded by separate action heads for each robot embodiment, $g^{\mathrm{ur5}}$ and $g^{\mathrm{panda}}$.

\begin{figure}[ht]
  \centering
  \includegraphics[width=\linewidth]{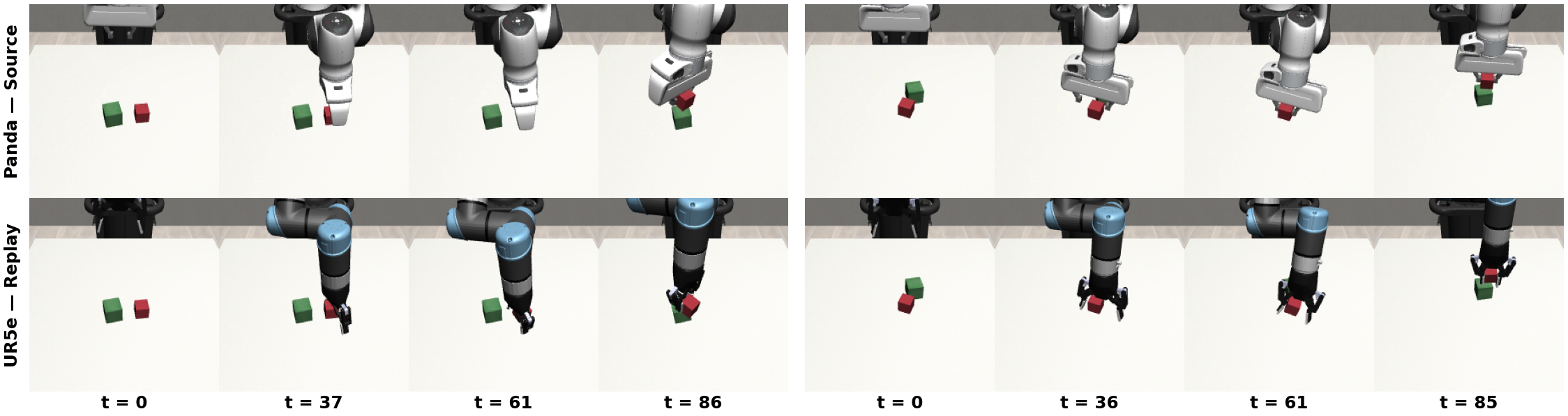}
  \vspace{-1em}
  \caption{Cross-embodiment open-loop transfer on MimicGen Stack. Despite swapping a 7-DoF Panda for a 6-DoF UR5e, the UR5e tracks the source trajectory.}
  \label{fig:panda_to_ur5}
\end{figure}

\textbf{Cross-embodiment open-loop transfer.} We infer latent actions from a Panda video, and replay on UR5e with its action head (\Cref{fig:panda_to_ur5}). \method{} produces UR5e joint trajectories that track the original Panda demonstration, indicating that \method{} captures action content decodable across embodiments. See \Cref{sec:xemb_quant_openloop} for quantitative results and \Cref{sec:xemb_openloop_appendix} for additional episodes, including failure cases.

\paragraph{Cross-embodiment co-training.}
Beyond open-loop transfer, we test whether demonstrations from another robot help the target robot learn a closed-loop policy on a new task from unlabeled videos. We use two MimicGen tasks, Square and Stack, and two robots, UR5e and Franka Panda. The target robot, UR5e, has action-labeled Square demonstrations and unlabeled Stack videos, while the source robot, Panda, has action labels for both tasks. We compare a LAM trained on UR5e data alone (UR5e only) with one co-trained on both robots (UR5e + Panda). For each LAM, we follow \Cref{sec:latent_policy} to train a latent policy on the UR5e Stack videos and decode its predictions using a linear head fit on UR5e Square demonstrations, evaluating on Stack over 100 closed-loop rollouts without any UR5e Stack action labels. As shown in \Cref{tab:xemb_closedloop_quant}, Panda demonstrations improve transfer from Square to Stack on the UR5e, raising success from 50\% to 72\%, while DreamDojo achieves 64\% under the same co-training setup.

\begin{table}[H]
    \centering
    \small
    \setlength{\tabcolsep}{8pt}
    \begin{tabular}{lcc}
    \toprule
    & \textbf{Single-embodiment} & \textbf{Co-training} \\
    Method & UR5e only & UR5e + Panda \\
    \midrule
    \method{} & \textbf{0.50} & \textbf{0.72} \\
    DreamDojo & 0.31 & 0.64 \\
    \bottomrule
    \end{tabular}
    \caption{Closed-loop success rates on UR5e Stack over
    100 rollouts under single-embodiment training and
    cross-embodiment co-training. All setups use a linear
    decoder fit on UR5e Square demonstrations, without
    UR5e Stack action labels.}
    \label{tab:xemb_closedloop_quant}
\end{table}

\begin{figure}[ht]
    \centering
    \includegraphics[width=\linewidth]{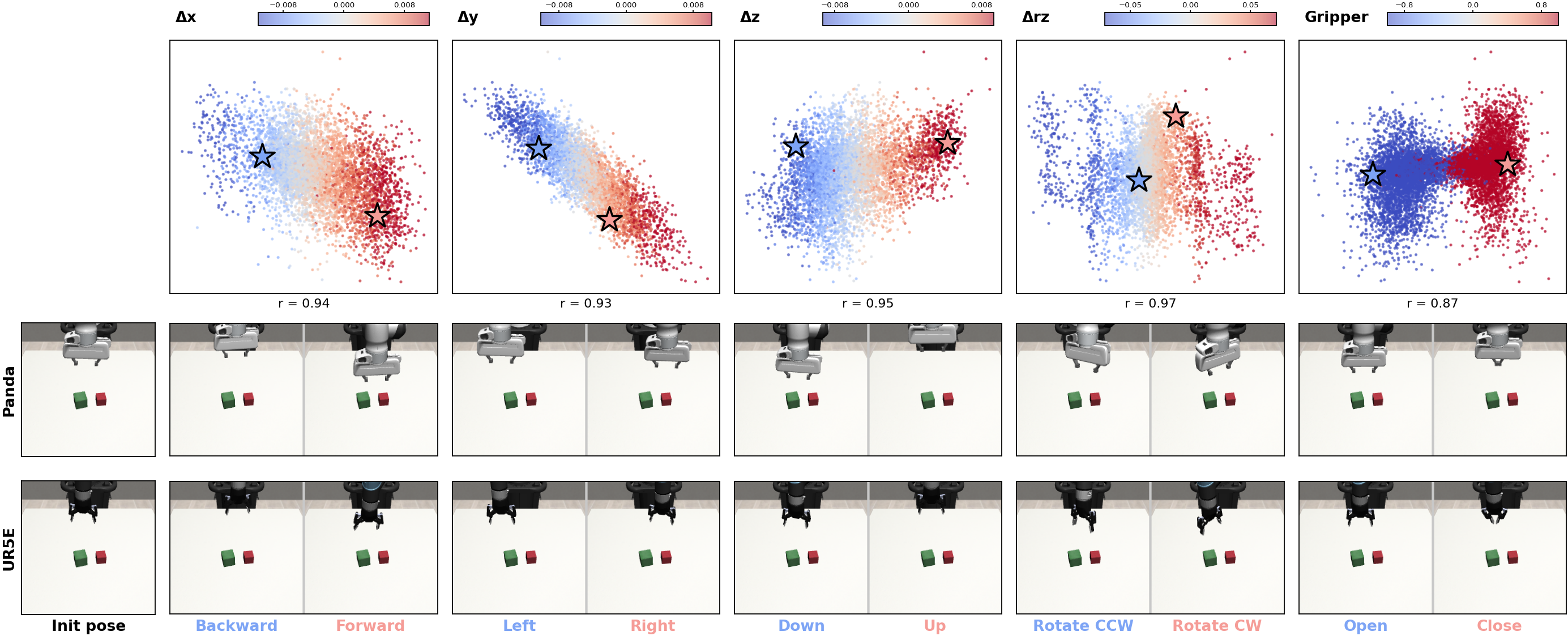}
    \vspace{-1em}
    \caption{Latent semantic analysis on \texttt{stack}. Top: pooled Panda and UR5e latents projected onto the CCA direction $w$ recovered for each end-effector target; color and inset bar indicate the target value, and $r$ denotes the canonical correlation. The blue/red $\star$ mark the low/high target latents used as $z_{\text{neg}}$ and $z_{\text{pos}}$. Bottom: Panda and UR5e rollouts after decoding the same $z_{\text{neg}}/z_{\text{pos}}$ through their respective action heads from a fixed initial pose.}
    \vspace{-1em}
    \label{fig:cca_rollouts}
\end{figure}

\textbf{Latent semantic analysis.}
To understand what enables this cross-embodiment transfer, we analyze whether physically interpretable end-effector directions emerge despite supervising auxiliary action heads only on per-robot delta joint commands $\Delta\mathbf{q}$ and a binary gripper command. From held-out demonstrations of both embodiments, we extract $\Delta x$, $\Delta y$, $\Delta z$, $\Delta r_z$, and the gripper command. We omit $\Delta r_x$ and $\Delta r_y$ because they remain near zero in the essentially planar demonstrations. Pooling latents across embodiments, we fit one-dimensional canonical correlation with each target, recovering a shared latent direction $w$ per target.

Latent projections along these directions correlate with their targets at $r = 0.94,\, 0.93,\, 0.95,\, 0.97,\, 0.87$, suggesting that each aligns with a single linear direction. Decoding latents from the bottom/top 5\% of each target value through the action heads produces Panda and UR5e rollouts along the expected axes, suggesting embodiment-agnostic action structure (Fig.~\ref{fig:cca_rollouts}).

\subsection{Executing zero-shot video plans}
\label{sec:video_planning}

\textbf{Zero-shot execution}. We test whether \method{} can convert generated video plans into robot actions for tasks unseen during training. \method{} is trained only on task-agnostic calibration data of random Franka arm motion, without target objects or task instructions (\Cref{sec:calibration_appendix}).

\begin{figure}[t]
    \centering
    \includegraphics[width=\textwidth]{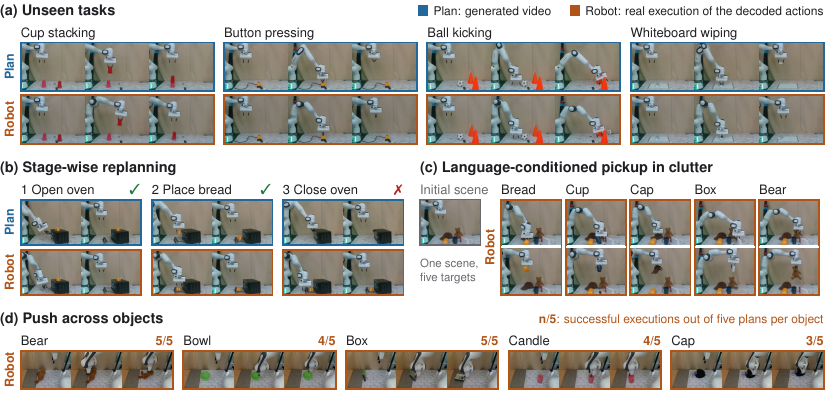}
    \caption{Zero-shot video plan execution. \emph{Plan} (blue) shows the generated video and \emph{Robot} (orange) shows the real Franka executing actions decoded from its latents.
    (a) Four unseen manipulation tasks.
    (b) Stage-wise oven task.
    (c) Language-conditioned pickup in clutter.
    (d) Push task across five objects, with successful executions out of five plans per object.}
    \label{fig:video_planning_combined}
\end{figure}

\begin{wraptable}{r}{0.41\textwidth}
    \vspace{-1em}
    \centering
    \small
    \setlength{\tabcolsep}{5pt}
    \begin{tabular}{l cc}
    \toprule
    Object & Successes & Success rate \\
    \midrule
    Green Bowl & 4/5 & 80\% \\
    White Box & 5/5 & 100\% \\
    Teddy bear & 5/5 & 100\% \\
    Glass-jar candle & 4/5 & 80\% \\
    Black Cap & 3/5 & 60\% \\
    \midrule
    Total & 21/25 & \textbf{84\%} \\
    \bottomrule
    \end{tabular}
    \caption{Real-robot video-plan execution on the Franka Panda. Five plans are accepted and executed open loop per object, each at a different initial position.}
    \label{tab:real_robot_results}
    \vspace{-1em}
\end{wraptable}
We first evaluate on a real-world push task across five objects (bowl, box, teddy bear, glass-jar candle, and cap) at five random initial positions each (25 episodes total), using side and top-down cameras. Given the initial scene images and a task instruction, an off-the-shelf video generator (Seedance 2.5) produces a video plan. Claude Opus 5.5 automates this step, iteratively prompting the generator and checking the generated side-by-side videos for plausible motion, cross-view consistency, and fingertip contact until it accepts a plan. \method{} then extracts latent actions from the accepted plan, and its action head maps them to end-effector commands for open-loop execution, without task-specific fine-tuning. \method{} achieves an 84\% (21/25) overall success rate (\Cref{tab:real_robot_results}; examples in \Cref{fig:video_planning_combined}(d)). Full experimental details are provided in \Cref{sec:real_robot_quant_appendix}.

\textbf{Diverse tasks}. We next apply the same pipeline to a more diverse set of tasks, using a single-camera model and manually screening the generated plans. We test four tasks unseen during calibration: \textit{cup stacking}, \textit{button pressing}, \textit{ball kicking}, and \textit{whiteboard wiping}. For each task, we generate a video plan from the initial real image and execute it with \method{}, without task-specific robot data or additional fine-tuning (\Cref{fig:video_planning_combined}a). We also evaluate language-conditioned pickup in a cluttered scene containing five objects. Given an instruction specifying the target object, the video generator produces a pickup plan that \method{} converts into robot actions. \Cref{fig:video_planning_combined}c shows the robot executions for all five targets. Finally, we test stage-wise replanning, executing each stage open-loop and using the resulting real image to generate the next plan. The robot successfully opens the oven and places the bread inside, but fails to close it (\Cref{fig:video_planning_combined}b). Additional episodes are shown in \Cref{sec:videoplan_appendix}.

Overall, given a good video plan, \method{} executes it with a high success rate, using a model trained only on task-agnostic calibration data and without task-specific robot data or fine-tuning. This suggests that pairing video generation with a latent action model is a promising approach to generalizing to new objects and tasks. We observe that current frontier video generation models can depict visually plausible motion that is physically unrealistic or inconsistent with the scene geometry, so generated plans still need to be screened before execution (\Cref{tab:plan_acceptance}), and the IDM can also predict inaccurate end-effector motion from generated frames during open-loop execution (\Cref{fig:videoplan_failures}). We expect continued progress in video generation to alleviate these limitations.

\subsection{Ablations}
\label{sec:ablation}

We ablate the components of \method{} and measure their impact following the same protocol as \Cref{sec:lam_comparison}, reporting the linear probe MSE across three random seeds.

\begin{table}[!h]
\vspace{-1em}
\centering
\resizebox{\textwidth}{!}{
\begin{tabular}{l c c c c c}
\toprule
Method & \shortstack{Push-T} & \shortstack{LIBERO 90/10} & \shortstack{MimicGen Stack} & \shortstack{VizDoom} & Avg.\ $\Delta$ \\
\midrule

\method{} full model
& 0.01 $\pm$ 0.01
& 0.10 $\pm$ 0.01
& 0.17 $\pm$ 0.01
& 0.39 $\pm$ 0.01
& -- \\

\midrule

No delta-obs
& 0.62 $\pm$ 0.02
& 0.15 $\pm$ 0.01
& 0.34 $\pm$ 0.01
& 0.57 $\pm$ 0.05
& $+0.25$ \\

No covariance regularization
& 0.02 $\pm$ 0.01
& 0.10 $\pm$ 0.01
& 0.14 $\pm$ 0.01
& 0.40 $\pm$ 0.01
& 0.00 \\

Causal IDM
& 0.01 $\pm$ 0.01
& 0.20 $\pm$ 0.01
& 0.16 $\pm$ 0.01
& 0.41 $\pm$ 0.01
& $+0.03$ \\

No temporal aggregation
& 0.02 $\pm$ 0.01
& 0.27 $\pm$ 0.01
& 0.20 $\pm$ 0.01
& 0.46 $\pm$ 0.01
& $+0.07$ \\

Short context ($h=2$)
& 0.02 $\pm$ 0.01
& 0.24 $\pm$ 0.01
& 0.23 $\pm$ 0.01
& 0.50 $\pm$ 0.03
& $+0.08$ \\

No autoregressive rollout
& 0.01 $\pm$ 0.01
& 0.10 $\pm$ 0.01
& 0.16 $\pm$ 0.01
& 0.56 $\pm$ 0.04
& $+0.04$ \\

Action supervision only
& 0.03 $\pm$ 0.01
& 0.10 $\pm$ 0.01
& 0.31 $\pm$ 0.02
& 0.56 $\pm$ 0.02
& $+0.08$ \\

Frozen ImageNet ResNet-34 encoder
& 0.42
& 0.42
& 0.48
& 0.58
& $+0.31$ \\

\bottomrule
\end{tabular}
}
\caption{Ablations across our four simulated environments, linear probe MSE. Avg.\ $\Delta$ is the change in MSE relative to the full model, averaged over the four environments.}
\label{tab:ablation}
\vspace{-1em}
\end{table}

\textbf{Delta-observation input.} Replacing feature differences with raw features significantly degrades performance, confirming that this inductive prior into model training is key to \method{}'s action representation learning performance. \Cref{sec:delta_context_appendix} repeats this comparison with a single frame pair.

\textbf{Covariance regularization.} Covariance regularization can help prevent collapse and stabilize training; we observe that \method{} can nevertheless train stably without it.

\textbf{Bidirectional IDM.} Using a causally masked IDM instead of a bidirectional one degrades performance on LIBERO and VizDoom, suggesting that access to the full context helps integrate transitions.

\textbf{Temporal aggregation.} Removing temporal aggregation during inference degrades performance.

\textbf{Observation context.} Reducing the observation context window from the default 8 frames to 2 frames degrades performance across all environments.

\textbf{Autoregressive rollout.} Teacher forcing significantly degrades performance on VizDoom.

\textbf{Action supervision only.} Training with only action supervision on the labeled trajectories degrades performance on Push-T, MimicGen, and VizDoom, showing that learning from unlabeled video contributes beyond the action labels. On LIBERO 90, all training trajectories are labeled and we see no significant difference.

\textbf{Learned encoder.} Replacing \method{}'s learned encoder with a frozen ImageNet-pretrained ResNet-34 of the same architecture degrades performance on every benchmark, supporting the benefit of learning the features used to construct latent actions. Frozen DINOv2 features show the same trend (\Cref{sec:frozen_encoder_appendix}).

%% file: tables/pusht_zero_grounding.tex
\begin{table}[!htbp]
    \centering
    \small
    \renewcommand{\arraystretch}{1.12}
    \setlength{\tabcolsep}{18pt}
    \begin{tabular}{lcc}
    \toprule
    Method & 0\% labels & 5\% labels \\
    \midrule
    Mean baseline & 1.10 & 1.10 \\
    Linear LAM & 0.86 $\pm$ 0.01 & 0.70 $\pm$ 0.10 \\
    \midrule
    LAPA & 1.03 $\pm$ 0.01 & 1.11 $\pm$ 0.01 \\
    AdaWorld & 0.74 $\pm$ 0.02 & 0.35 $\pm$ 0.17 \\
    DreamDojo & 0.86 $\pm$ 0.01 & 0.05 $\pm$ 0.01 \\
    CoMo & 0.73 & 0.50 \\
    DiLA & 0.80 & 0.04 \\
    Moto & 1.11 & 0.65 \\
    villa-X & 0.93 & 0.09 \\
    \midrule
    \rowcolor{gray!12}
    \textbf{\method{} (Ours)} & 0.84 $\pm$ 0.05 & \textbf{0.01 $\pm$ 0.01} \\
    \bottomrule
    \end{tabular}
    \caption{Linear probe MSE ($\downarrow$) on Push-T with 0\% and 5\% ground-truth action supervision.}
    \label{tab:pusht_zero_grounding}
\end{table}

%% file: tables/linear_probe_main.tex
\begin{table}[t]
    \vspace{-1em}
    \centering
    \small
    \setlength{\tabcolsep}{6pt}
    \begin{tabular}{l cccc}
    \toprule
    Method & \shortstack{Push-T} & \shortstack{LIBERO 90/10} & \shortstack{MimicGen Stack} & \shortstack{VizDoom} \\
    \midrule
    Mean baseline & 1.10 & 0.91 & 1.21 & 0.99 \\
    Linear LAM & 0.70 $\pm$ 0.10 & 0.56 $\pm$ 0.04 & 0.53 $\pm$ 0.01 & 0.57 $\pm$ 0.01 \\
    \midrule
    LAPA & 1.11 $\pm$ 0.01 & 0.74 $\pm$ 0.12 & 0.74 $\pm$ 0.05 & 0.63 $\pm$ 0.03 \\
    AdaWorld & 0.35 $\pm$ 0.17 & 0.14 $\pm$ 0.01 & 0.67 $\pm$ 0.04 & 0.62 $\pm$ 0.03 \\
    DreamDojo & 0.05 $\pm$ 0.01 & 0.13 $\pm$ 0.01 & 0.24 $\pm$ 0.01 & 0.42 $\pm$ 0.01 \\
    CoMo & 0.50 & 0.49 & 0.28 & 0.38 \\
    DiLA & 0.04 & 0.19 & 0.22 & \textbf{0.31} \\
    Moto & 0.65 & 0.59 & 0.60 & 0.47 \\
    villa-X & 0.09 & 0.18 & 0.35 & 0.44 \\
    \midrule
    \rowcolor{gray!10}
    \textbf{\method{} (Ours)} & \textbf{0.01 $\pm$ 0.01} & \textbf{0.10 $\pm$ 0.01} & \textbf{0.17 $\pm$ 0.01} & 0.39 $\pm$ 0.01 \\
    \bottomrule
    \end{tabular}

    \caption{Linear probe MSE ($\downarrow$) on held-out trajectories.}
    \vspace{-1.5em}
    \label{table:linear_probe_main}
\end{table}

%% file: tables/latent_policy_main.tex
\begin{table}[H]
    \centering
    \small
    \setlength{\tabcolsep}{6pt}
    \begin{tabular}{l cccc}
    \toprule
    Method & \shortstack{Push-T} & \shortstack{LIBERO 90/10} & \shortstack{MimicGen Stack} & \shortstack{VizDoom} \\
    \midrule
    Oracle & 0.64 $\pm$ 0.01 & 0.90 $\pm$ 0.01 & 0.92 $\pm$ 0.02 & 1.00 $\pm$ 0.01 \\
    \midrule
    Linear LAM & 0.09 $\pm$ 0.01 & 0.26 $\pm$ 0.06 & 0.22 $\pm$ 0.02 & 0.99 $\pm$ 0.01 \\
    LAPA & 0.07 $\pm$ 0.01 & 0.04 $\pm$ 0.04 & 0.09 $\pm$ 0.01 & 0.88 $\pm$ 0.09 \\
    AdaWorld & 0.17 $\pm$ 0.06 & 0.62 $\pm$ 0.05 & 0.02 $\pm$ 0.01 & 0.41 $\pm$ 0.10 \\
    DreamDojo & \textbf{0.57 $\pm$ 0.02} & 0.71 $\pm$ 0.01 & 0.82 $\pm$ 0.04 & 0.96 $\pm$ 0.01 \\
    CoMo & 0.17 & 0.23 & 0.74 & \textbf{1.00} \\
    DiLA & 0.45 & 0.61 & 0.75 & 0.96 \\
    Moto & 0.11 & 0.22 & 0.07 & 0.99 \\
    villa-X & 0.51 & 0.70 & 0.55 & 0.98 \\
    \midrule
    \rowcolor{gray!10}
    \textbf{\method{} (Ours)} & \textbf{0.56 $\pm$ 0.02} & \textbf{0.84 $\pm$ 0.01} & \textbf{0.90 $\pm$ 0.01} & 0.98 $\pm$ 0.02 \\
    \bottomrule
    \end{tabular}

    \caption{Latent policy performance ($\uparrow$) across environments with DynaMo features.}
    \vspace{-1em}
    \label{table:latent_policy_success}
\end{table}

%% file: related_works.tex
\section{Related Works}
\label{sec:related_works}
\subsection{Latent Actions}

Latent actions enable scalable robot learning from action-free video, supporting generalist foundation models~\citep{bruce2024genie, bjorck2025gr00t}, world models~\citep{gao2026dreamdojo, gao2025adaworld, garrido2026learning, xie2025latent}, and large-scale Vision-Language-Action (VLA) pipelines~\citep{ye2024latent}. To separate action from visual nuisance, prior work uses information bottlenecks ranging from discrete vector quantization~\citep{schmidt2023learning, chen2025moto, ye2024latent, routray2025vipra} to continuous regularization via sparsity or noise~\citep{garrido2026learning} and transformer-based continuous bridges~\citep{tian2024predictive}. Auxiliary objectives such as optical flow consistency~\citep{routray2025vipra} and video reconstruction~\citep{chen2025moto} further ground the latents in physical dynamics and discourage shortcut learning.

Despite this progress, evaluating the quality of latent actions in isolation remains an open question. Most prior work evaluates representations through end-to-end fine-tuning~\citep{chen2025moto, ye2024latent, routray2025vipra, tian2024predictive} or indirect visual generative metrics~\citep{gao2026dreamdojo, gao2025adaworld, garrido2026learning}. While isolated metrics like classification~\citep{nie2026lary} or linear probing~\citep{nikulin2025latent} exist, their correlation to physical execution remains ambiguous. \method{} treats latent action learning as a standard representation learning problem. Using a unified semi-supervised framework with limited action grounding, \method{} evaluates its frozen representations through both linear probing and downstream policy success, allowing us to directly quantify standalone representation quality independently of the downstream architecture.

\subsection{Learning Behaviors from Videos}

To reduce reliance on action-labeled data, recent work learns behaviors from diverse video sources, including internet-scale human videos~\citep{mendonca2023structured, majumdar2023we, egodex, hop, goswami2025world}, demonstrations~\citep{bahl2022human, guzey2025bridging}, and robot videos~\citep{wen2023any, tian2024predictive, open_x_embodiment_rt_x_2023, droid}. Early approaches bridge the embodiment gap through reinforcement learning, keypoint-based behavior cloning, or dataset alignment~\citep{bahl2022human, guzey2025bridging, haldar2025point, xie2026human2robot, cui2026contact}. In parallel, World Action Models use video prediction to ground policy learning in physical dynamics~\citep{li2025unified, dreamzero}. More recently, video diffusion models have enabled generative imitation~\citep{du2023learning, ko2023learning, patel2025robotic}, where executable actions are inferred from generated visual plans by inverse dynamics or correspondence tracking~\citep{tian2024predictive, du2023learning, dreamzero, ko2023learning, bharadhwaj2024track2act}. Building on this direction, our method learns executable latent actions from action-free video, enabling latent policy learning in simulation and zero-shot execution of generated video plans on real robots.

\subsection{Self-supervised Learning from Pixels}

Self-Supervised Learning (SSL) has evolved from representation learning of images~\citep{grill2020bootstrap, oquab2023dinov2, he2022masked} to videos~\citep{tong2022videomae, vjepa, assran2025v}. Because annotations are expensive at scale, SSL techniques demonstrate superior scalability ~\citep{fan2025scaling}. Methods broadly split by how they avoid representation collapse. Contrastive approaches repel negative pairs~\citep{oord2018representation, simclr, he2020momentum, sermanet2018time}, while non-contrastive approaches rely on architectural asymmetry or explicit regularizers on the embedding statistics~\citep{chen2021exploring, oquab2023dinov2, zbontar2021barlow, bardes2021vicreg, balestriero2025lejepa}. \method{} adapts this toolkit to latent action learning.

%% file: conclusion.tex
\section{Conclusion and Limitations}

We presented \method{}, a latent action model that builds a delta-observation prior into jointly learned visual and action representations. By constructing latent actions from observation embedding differences and training with autoregressive forward prediction and action grounding, \method{} achieves the lowest linear probe error across three of the four sim benchmarks and supports strong downstream policy learning in latent action space. Our unified evaluation assesses frozen action representations through both linear decodability and downstream control. Beyond that, \method{} supports cross-embodiment transfer and zero-shot execution of generated video plans on a real Franka arm.

Consistent with prior work, our experiments show that delta-observation conditioning alone does not ensure alignment with the environment's action space. Real-robot execution remains sensitive to errors, particularly around depth and contact. Generating physically consistent videos remains an open challenge, and advances in this area could improve downstream execution. Future work should investigate scaling to more diverse videos and embodiments, incorporating pretrained representations, and closed-loop control to correct execution errors.

%% file: appendix.tex
\appendix

\section{Environment and dataset details}
\label{appdx: environment_details}

We evaluate latent action representations on four benchmarks: PushT, LIBERO 90/10, MimicGen, and VizDoom. These environments cover planar manipulation, multi-task robot manipulation, cross-embodiment robot manipulation, and egocentric navigation. For PushT, MimicGen, and VizDoom, each latent action model is trained primarily from observation sequences, with 5\% of all trajectories paired with ground-truth actions to jointly supervise the latent action model and linear action head. LIBERO follows a separate task-transfer protocol, where we train on LIBERO 90 and evaluate transfer to LIBERO 10.

\paragraph{PushT.}
PushT is a planar contact-rich manipulation task in which a circular pusher moves a T-shaped rigid body into a fixed target region. We use the standard PushT dataset from Diffusion Policy~\citep{Chi2023DiffusionPV}, which contains 206 expert demonstrations. Observations are top-down RGB renderings of the workspace. Actions are two-dimensional relative pusher commands. During evaluation, we execute the learned policy in the environment and report final target coverage, where a score of 1.0 corresponds to perfect coverage of the target region. We use 100 evaluation rollouts.

\paragraph{LIBERO 90/10.}
LIBERO 90/10 is a suite of goal-conditioned simulated robot manipulation tasks from LIBERO~\citep{liu2023libero}. We use the full LIBERO 90 dataset for training and the LIBERO 10 tasks for evaluating task transfer. Each task is performed by a simulated Franka Panda robot. Observations contain two RGB camera views: a fixed third-person view and a wrist-mounted view. Actions are robot control commands normalized to $[-1, 1]$ following the dataset convention. We jointly train the latent action model and linear action head across all LIBERO 90 tasks using ground-truth actions, and evaluate whether the learned representation transfers to the LIBERO 10 tasks. At evaluation time, we run 100 rollouts in total and report the average task success rate.

\paragraph{MimicGen.}
MimicGen is a robot manipulation benchmark generated from a small number of human demonstrations~\citep{mandlekar2023mimicgen}. We use MimicGen to evaluate both downstream latent-policy performance and the cross-embodiment transfer properties of the learned latent action space. Observations contain two RGB camera views: an external agent-view camera and a wrist-mounted camera. Actions are represented in the robot joint velocity space and normalized, with a binary gripper command.

For the cross-embodiment experiments, we use the MimicGen Stack task with two robot embodiments: a Franka Panda arm and a UR5e arm. The two embodiments differ in kinematics, joint dimensionality, and gripper hardware. We therefore share the observation encoder and latent action projector across both embodiments, but use separate lightweight action heads for each robot. This setup tests whether the latent representation captures transition structure that is shared across embodiments, while allowing the final decoder to map the shared latent into embodiment-specific controls. For open-loop transfer, we infer a latent action sequence from a source demonstration in one embodiment, decode the same latents through the other embodiment's action head, and replay the resulting commands in the target robot environment.

\paragraph{VizDoom.}
VizDoom is an egocentric benchmark based on the Doom game engine~\citep{wydmuch2018vizdoom}. We use a single continuous-control navigation task "My Way Home" with randomized agent initial states. The dataset contains 1000 trajectories. Observations are first-person RGB images at native resolution $160 \times 120$. The action space is three-dimensional and controls the agent camera yaw velocity, forward/backward velocity, and left/right velocity. We evaluate the learned latent policy over 100 rollouts and report average success rate.

\paragraph{Real-world Franka calibration data.}
The Franka calibration dataset contains task-agnostic data collected on a real Franka Panda arm. Each trajectory begins at a fixed front-facing home pose and randomly covers the workspace visible to the camera, with random rotations and gripper toggles. Observations are camera images at $30\,\text{Hz}$, paired with $60\,\text{Hz}$ absolute end-effector states; $7$-dim delta actions are computed offline from consecutive states. The position and rotation channels are normalized to zero mean and unit variance, and the gripper channel is encoded as a binary value ($-1$ open, $+1$ closed) carrying the absolute next-frame gripper state. The dataset contains no task-specific behavior and is used to train the inverse-dynamics models for downstream video planning. We evaluate on manipulation tasks that are unseen during calibration. See \Cref{sec:calibration_appendix} for details.

\section{WebSSL latent policy results}
\label{sec:webssl_appendix}

To assess sensitivity to the visual representation, we repeat the latent-policy evaluation from Table~\ref{table:latent_policy_success} using WebSSL CLS features, following Patch Policy~\citep{zhou2026patchpolicyefficientembodied}, in place of the DynaMo features for all methods and environments. We observe similar rankings between baselines across encoder choices (\Cref{tab:webssl_latent_policy}).

\begin{table}[htbp]
\centering
\caption{Latent policy performance ($\uparrow$) across environments with WebSSL CLS features.}
\label{tab:webssl_latent_policy}
\small
\begin{tabular}{lcccc}
\toprule
Method & \shortstack{Push-T} & \shortstack{LIBERO 90/10} & \shortstack{MimicGen Stack} & \shortstack{VizDoom} \\
\midrule

\rowcolor{gray!15}
Oracle
& $0.47 \pm 0.01$
& $0.97 \pm 0.01$
& $0.25 \pm 0.03$
& $1.00 \pm 0.01$ \\

Linear LAM
& $0.09 \pm 0.01$
& $0.32 \pm 0.03$
& $0.09 \pm 0.01$
& $\mathbf{0.96 \pm 0.02}$ \\

LAPA
& $0.07 \pm 0.01$
& $0.04 \pm 0.05$
& $0.04 \pm 0.02$
& $0.85 \pm 0.13$ \\

AdaWorld
& $0.12 \pm 0.04$
& $0.72 \pm 0.02$
& $0.01 \pm 0.01$
& $0.24 \pm 0.05$ \\

DreamDojo
& $\mathbf{0.40 \pm 0.01}$
& $0.82 \pm 0.03$
& $0.11 \pm 0.02$
& $\mathbf{0.95 \pm 0.03}$ \\

\method{} (Ours)
& $\mathbf{0.42 \pm 0.02}$
& $\mathbf{0.90 \pm 0.01}$
& $\mathbf{0.27 \pm 0.02}$
& $\mathbf{0.96 \pm 0.02}$ \\
\bottomrule
\end{tabular}
\end{table}

\section{Multi-task latent actions and policies}
\label{sec:multitask_appendix}

We evaluate whether \method{}’s performance extends to learning a shared latent action model across multiple tasks. We train \method{} and DreamDojo on four tasks each in MimicGen and VizDoom, using 1,000 demonstrations per task with action labels for 5\% of demonstrations. Following \Cref{sec:lam_comparison,sec:latent_policy}, we evaluate linear probe MSE and downstream latent policy success.

\textbf{Multi-task MimicGen.} We extend the single-task MimicGen Stack setting to four tasks: Stack, Square, Stack Three, and Threading, with 1{,}000 demonstrations each. 5\% of each task has ground-truth action labels.

\textbf{Multi-task VizDoom.} We extend the single-task VizDoom My Way Home setting to four scenarios that share the same agent and action space: My Way Home, Health Gathering, Deadly Corridor, and Arena, with 1{,}000 demonstrations each. They add a survival task (Health Gathering: collect medkits to stay alive) and two goal-reaching tasks on new maps (Deadly Corridor and Arena). 5\% of each task has ground-truth action labels.

\begin{table}[H]
    \centering
    \small
    \setlength{\tabcolsep}{8pt}
    \begin{tabular}{l cc cc}
    \toprule
    & \multicolumn{2}{c}{MimicGen, 4 tasks} & \multicolumn{2}{c}{VizDoom, 4 tasks} \\
    \cmidrule(lr){2-3} \cmidrule(lr){4-5}
    Method & Policy ($\uparrow$) & Probe ($\downarrow$) & Policy ($\uparrow$) & Probe ($\downarrow$) \\
    \midrule
    \textit{Ground-truth action} & \textit{0.57} & -- & \textit{1.00} & -- \\
    \midrule
    DreamDojo & 0.35 & 0.14 & 0.95 & 0.23 \\
    \method{} (Ours) & \textbf{0.50} & \textbf{0.08} & \textbf{0.99} & \textbf{0.17} \\
    \bottomrule
    \end{tabular}
    \caption{Multi-task latent policy success rate and linear probe MSE on MimicGen and VizDoom, with one LAM trained on four tasks per environment. The first row is a policy trained on ground-truth actions.}
    \label{tab:multitask}
\end{table}

\textbf{Results.} \method{} achieves lower probe error and higher policy success than DreamDojo in both environments (\Cref{tab:multitask}). Its policies achieve 50\% success on MimicGen and 99\% on VizDoom, compared with 57\% and 100\% for policies trained on ground-truth actions.

\section{Cross-embodiment evaluation details}
\label{sec:xemb_quant_appendix}

We quantify the cross-embodiment results of \Cref{sec:cross_embodiment} on MimicGen with a 7-DoF Franka Panda and a 6-DoF UR5e, and compare with DreamDojo.

\subsection{Open-loop transfer}
\label{sec:xemb_quant_openloop}

\textbf{Per-step decoding.} We train \method{} and DreamDojo LAM on the same unpaired demonstrations of both robots, each with one linear delta-joint head per robot, and evaluate on 50 held-out demonstrations per direction. At each step, we encode the source robot video, and use the target robot action head to decode target joint actions. We report the end-effector position error per step against the source's end-effector motion retargeted onto the target robot (mm per step, mean over all steps).

\begin{table}[H]
    \centering
    \small
    \setlength{\tabcolsep}{8pt}
    \begin{tabular}{l cc}
    \toprule
    & \shortstack{Panda (7-DoF) \\ $\downarrow$ \\UR5e (6-DoF)} & \shortstack{UR5e (6-DoF) \\$\downarrow$\\Panda (7-DoF)} \\
    \midrule
    Mean end-effector motion (mm) & 6.56 & 7.19 \\
    \midrule
    DreamDojo (mm) & 1.35 & 1.77 \\
    \method{} (Ours) (mm) & \textbf{1.29} & \textbf{1.56} \\
    \bottomrule
    \end{tabular}
    \caption{Per-step cross-embodiment decoding error ($\downarrow$) on 50 held-out demonstrations per direction. The first row is the mean end-effector motion per step, for scale.}
    \label{tab:xemb_openloop_quant}
\end{table}

\method{} has lower per-step error than DreamDojo in both directions, including from the 6-DoF UR5e to the 7-DoF Panda (\Cref{tab:xemb_openloop_quant}).

\textbf{Open-loop execution.} In the open-loop setup of \Cref{sec:cross_embodiment}, the UR5e's delta-joint head executes the Panda's held-out trajectories without feedback control. As the failure cases in \Cref{sec:xemb_openloop_appendix} show, while each step is decoded accurately (\Cref{tab:xemb_openloop_quant}), open-loop rollout gradually accumulates error over time. Fully open-loop transfer succeeds in 4/50 trajectories for both \method{} and DreamDojo, with a mean end-effector tracking error over all timesteps and trajectories of 4.4 cm for \method{} and 4.7 cm for DreamDojo.

\subsection{Additional open-loop episodes} 
\label{sec:xemb_openloop_appendix} 

\begin{figure}[ht] 
    \centering 
    \includegraphics[width=0.9\linewidth]{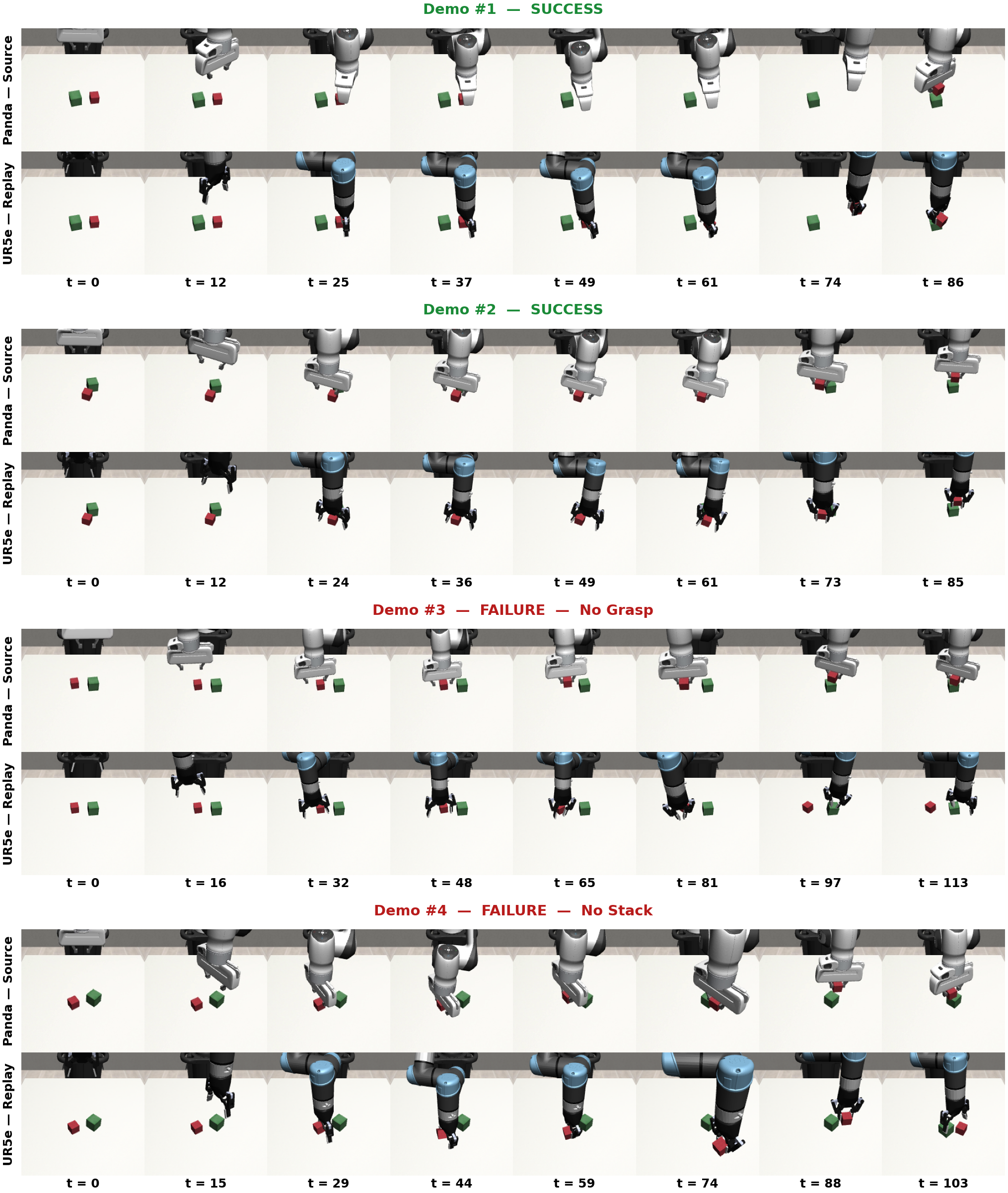}
    \caption{Additional Panda$\rightarrow$UR5e open-loop transfer episodes. Each block: top row is the source Panda video, bottom row is the UR5e env executing actions decoded from the Panda latents through the UR5e head; columns are time-aligned. Top two: successes. Bottom two: \emph{No Grasp} and \emph{No Stack} failure modes.} 
    \label{fig:xemb_openloop_appendix} 
\end{figure}

As a supplement to the main-text result (Fig.~\ref{fig:panda_to_ur5}), Fig.~\ref{fig:xemb_openloop_appendix} shows four additional Panda$\rightarrow$UR5e open-loop transfer episodes: two successes (from different source demos) and two failures covering the qualitatively distinct failure modes we observe. \textbf{No Grasp}: the UR5e tracks the reach but closes its gripper too early or misaligned and never lifts cube\,A. \textbf{No Stack}: cube\,A is lifted but accumulated open-loop drift causes the place to miss cube\,B. We observe that while per-frame tracking is preserved across embodiments, fully open-loop rollout drifts over time.

\section{Real-robot calibration and additional video-planning results}
\label{sec:real_robot_appendix}

\subsection{Calibration dataset and background augmentation}
\label{sec:calibration_appendix}

\begin{figure}[ht]
    \centering
    \includegraphics[width=\linewidth]{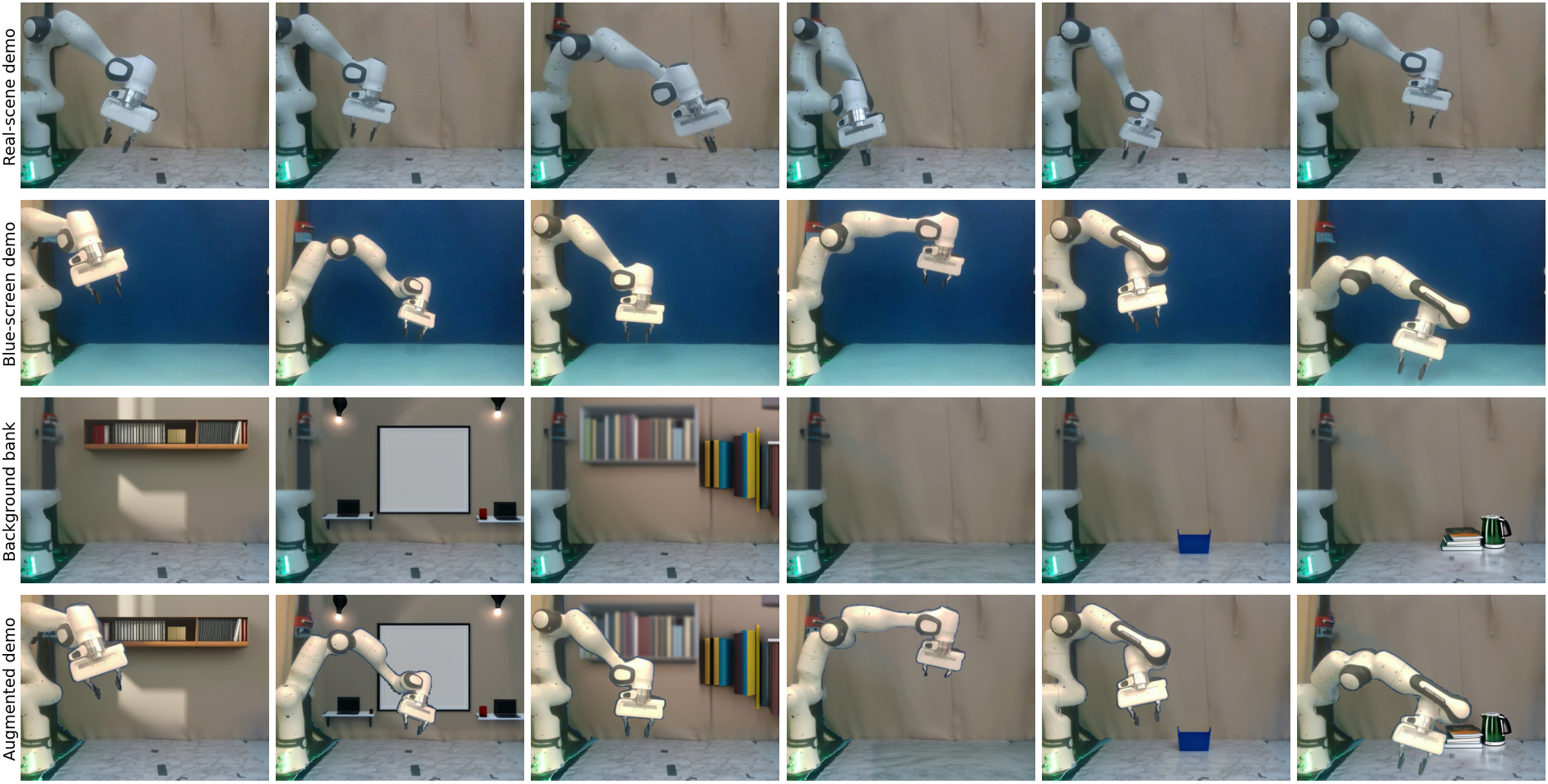}
    \caption{Calibration data and background augmentation on the real
    Franka.
    (a) Single-camera model. Top row: task-agnostic real-scene
    demonstrations, used unmodified. Second row: blue-screen
    demonstrations with per-frame robot masks. Third row: backgrounds
    generated by applying SDXL inpainting to arm-free images of the
    real scene, with backdrop and tabletop variations or added
    distractor objects. Bottom row: blue-screen frames composited over
    backgrounds from the bank.
    (b) Two-camera model, with time-matched side and top-down views.
    Top row: blue-screen calibration demonstrations. Middle row:
    view-specific backgrounds from the bank. Bottom row: both views
    composited over their backgrounds.}
    \label{fig:bg_aug}
\end{figure}

\paragraph{Calibration dataset.}
We train two models for the real-robot experiments in
\Cref{sec:video_planning}. The single-camera model used for the
diverse-task experiments is trained on 285 blue-screen demonstrations
and 222 real-scene demonstrations. The two-camera model used for the
quantitative push task is trained on 699 two-camera random-motion
calibration episodes with the same background augmentation described
below. All clips are task-agnostic: they are
collected without target objects or task instructions.
Fig.~\ref{fig:bg_aug}(a) shows examples of the real-scene and
blue-screen clips used for the single-camera model, and
Fig.~\ref{fig:bg_aug}(b) shows the side and top-down blue-screen
clips used for the two-camera model.

\paragraph{Background augmentation.}
We use background augmentation to account for appearance differences
between calibration and deployment (Fig.~\ref{fig:bg_aug}). For the
285 blue-screen demonstrations, we replace the background using
precomputed robot masks for each frame. We construct a bank of 196
backgrounds from seven arm-free images recovered from the 222
real-scene demonstrations. To recover these images, we take the mode
of each pixel's color histogram over time, then fill the remaining
static arm region with the nearest clean pixels. Using SDXL~\citep{podell2024sdxl} inpainting,
we create 112 variations of the backdrop and tabletop and another 84
images containing one to three distractor objects at random table
locations. Pixels outside the inpainting masks remain unchanged.
The third row of Fig.~\ref{fig:bg_aug}(a) shows examples from the bank.

For each training window, we uniformly sample a background $b$ from
the training portion of the bank and composite each frame as
\[
    \tilde{x}_t = m_t \odot x_t + (1-m_t) \odot b,
\]
where $x_t$ is the original frame and $m_t$ is its robot mask.
The bottom row of Fig.~\ref{fig:bg_aug}(a) shows the resulting composites.
We keep the background fixed within each window and sample a new one
each time the window is used during training. We train on both
the augmented blue-screen demonstrations and the original real-scene
demonstrations, using the same action-normalization statistics.
We hold out 15\% of the background images for validation and assign
each validation window a fixed background from this set, allowing
evaluation on backgrounds not seen during training.

For the two-camera model, we apply the same mask-based compositing
to each camera view separately, using a background bank built for
that view (Fig.~\ref{fig:bg_aug}(b)).

\subsection{Additional video-planning episodes}
\label{sec:videoplan_appendix}

\begin{figure}[t]
    \centering
    \includegraphics[width=\linewidth]{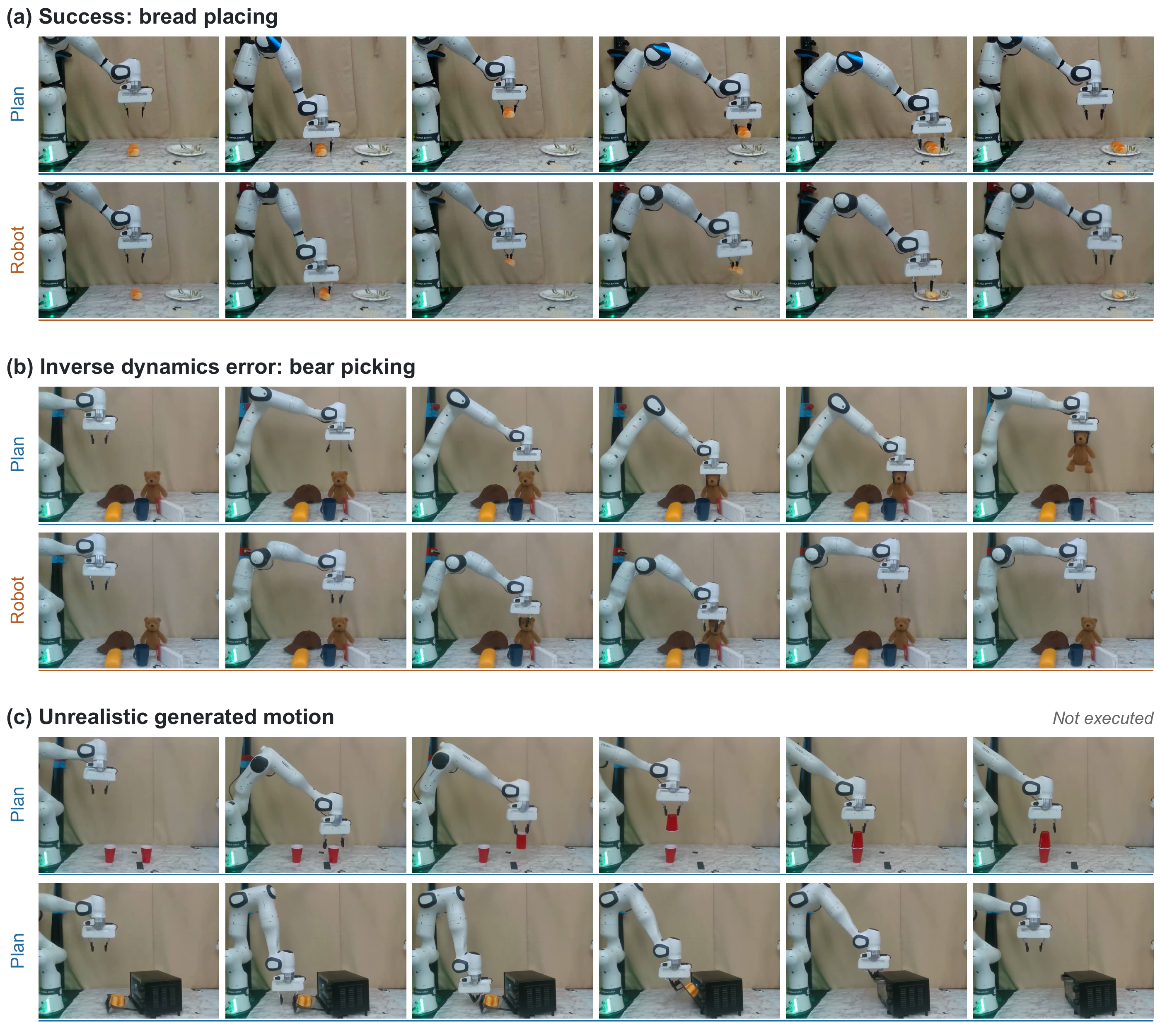}
    \caption{Additional real-Franka video-planning examples,
    with six frames per row.
    (a) Successful bread placement.
    (b) Inverse dynamics error during bear picking.
    In (a) and (b), \emph{Plan} shows the generated source video
    and \emph{Robot} shows the real Franka executing actions
    decoded from its latents. Paired rows are sampled at
    corresponding relative times within each clip.
    (c) Unrealistic generated motion for cup stacking (top)
    and oven closing (bottom); neither plan was executed
    on the real robot.}
    \label{fig:videoplan_appendix}
\end{figure}

\begin{figure}[t]
    \centering
    \includegraphics[width=\linewidth]{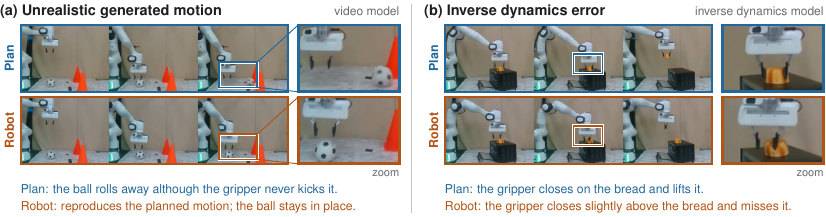}
    \caption{Two main failure modes of video-plan execution, with a zoom on the highlighted region of each row.
    (a) Unrealistic generated motion: the ball rolls away in the plan although the gripper never kicks it.
    (b) Inverse dynamics error: the gripper closes slightly above the bread and misses the grasp.
    \emph{Plan} shows the generated video and \emph{Robot} shows the real Franka executing actions decoded from its latents.}
    \label{fig:videoplan_failures}
\end{figure}

Figure~\ref{fig:videoplan_appendix} supplements the main-text results
in Fig.~\ref{fig:video_planning_combined} with an additional successful
execution, an inverse dynamics error, and two examples of
unrealistic generated motion. Figure~\ref{fig:videoplan_failures} shows the two main failure
modes on the main-text tasks.

\paragraph{Successful execution.}
In Fig.~\ref{fig:videoplan_appendix}(a), the real Franka successfully
picks up the bread and places it on the plate in open loop, using
actions decoded from the generated video's latent actions.

\paragraph{Inverse dynamics error.}
In Fig.~\ref{fig:videoplan_appendix}(b), the generated video depicts
a successful bear pickup, but the real robot misses the grasp and
retracts without lifting the bear. This example illustrates a
discrepancy between the generated plan and the motion produced
by the decoded actions.

\paragraph{Unrealistic generated motion.}
Figure~\ref{fig:videoplan_appendix}(c) shows physically implausible
generated motion for cup stacking and oven closing.
Because these plans were visibly implausible, we did not execute
them on the real robot and show only the generated videos.

\paragraph{Main failure modes.}
We observe failures in both video generation and inverse dynamics (\Cref{fig:videoplan_failures}). In the ball-kicking example (a), the generated video shows the ball rolling after the gripper touches it and stops, despite no kicking motion; the robot reproduces the planned motion and the ball stays in place. With a single camera, the monocular view also makes object depth ambiguous, which can lead to generated motion at the wrong depth relative to the target object. The IDM can also predict inaccurate end-effector motion from the generated frames, leading to missed contacts or failed grasps. In the second example (b), the gripper closes about 1\,cm above the bread and fails to grasp it.

\subsection{Quantitative push-task details}
\label{sec:real_robot_quant_appendix}

\paragraph{Automated planning and success criterion.}
For each episode in \Cref{tab:real_robot_results}, we concatenate the side and top-down initial camera images side by side into a single frame. Claude Opus 5.5 calls the Seedance 2.5 API with this frame and a prompt describing the scene and desired push, revising the prompt and retrying until it judges the generated plan visually acceptable. In total, Claude makes 327 video generation calls and accepts 25 final plans (\Cref{tab:plan_acceptance}). An open-loop execution is counted as a success if the robot makes contact with the object and pushes it toward the side-view camera.

\paragraph{Failure modes.}
Per-step IDM errors can accumulate during open-loop execution, particularly when the camera views provide ambiguous motion cues; errors along the push direction or in height cause the fingers to stop short, overshoot, or slide over the object. Generating physically accurate plans also remains a bottleneck. For example, Seedance 2.5 struggles to depict a clean sideways push of the glass-jar candle, requiring 132 generation calls to obtain five accepted plans.

\begin{table}[H]
    \centering
    \small
    \setlength{\tabcolsep}{8pt}
    \begin{tabular}{l cccc}
    \toprule
    Object & Videos generated & Plans accepted & Successes & Success rate \\
    \midrule
    Green Bowl & 39 & 5 & 4/5 & 80\% \\
    White Box & 67 & 5 & 5/5 & 100\% \\
    Teddy bear & 56 & 5 & 5/5 & 100\% \\
    Glass-jar candle & 132 & 5 & 4/5 & 80\% \\
    Black Cap & 33 & 5 & 3/5 & 60\% \\
    \midrule
    Total & 327 & 25 & 21/25 & \textbf{84\%} \\
    \bottomrule
    \end{tabular}
    \caption{Plan acceptance statistics and execution results for the push task of \Cref{tab:real_robot_results}. Videos generated counts all generation calls made to obtain the five accepted plans per object.}
    \label{tab:plan_acceptance}
\end{table}

Overall, given a good video plan, \method{} executes it with a high success rate, using a model trained only on task-agnostic calibration data and without task-specific robot data or fine-tuning. Current frontier video generation models can depict visually plausible motion that is physically unrealistic or inconsistent with the scene geometry, so generated plans still need to be screened before execution. We expect continued progress in video generation to alleviate this limitation.

\section{Learned versus frozen pretrained embeddings}
\label{sec:frozen_encoder_appendix}

We test whether jointly learning the visual encoder improves latent action learning compared with using frozen pretrained features. We replace \method{}’s learned encoder with three frozen alternatives: ImageNet-pretrained ResNet-34, DINOv2 ViT-S/14 patch tokens, and mean-pooled DINOv2 features. All variants use delta-observation inputs and the same training objectives. The ResNet-34 comparison also keeps the encoder architecture fixed. We report linear probe MSE and downstream latent policy performance following \Cref{sec:lam_comparison,sec:latent_policy}.

\begin{table}[H]
    \centering
    \small
    \setlength{\tabcolsep}{6pt}
    \begin{tabular}{l cccc}
    \toprule
    Encoder & Push-T & LIBERO 90/10 & MimicGen Stack & VizDoom \\
    \midrule
    Learned ResNet-34 (\method{}) & \textbf{0.01 / 0.56} & \textbf{0.10 / 0.84} & \textbf{0.17 / 0.90} & \textbf{0.39 / 0.98} \\
    \midrule
    Frozen ImageNet ResNet-34 & 0.42 / 0.11 & 0.42 / 0.54 & 0.48 / 0.26 & 0.58 / 0.57 \\
    Frozen DINOv2 ViT-S/14, patch tokens & 0.18 / 0.17 & 0.21 / 0.77 & 0.23 / 0.34 & 0.43 / 0.91 \\
    Frozen DINOv2 ViT-S/14, pooled & 0.33 / 0.12 & 0.36 / 0.54 & 0.38 / 0.25 & 0.46 / 0.74 \\
    \bottomrule
    \end{tabular}
    \caption{\method{} with its learned encoder versus the same model on frozen pretrained encoders. Each cell is linear probe MSE ($\downarrow$) / latent policy performance ($\uparrow$).}
    \label{tab:frozen_encoder}
\end{table}

\textbf{Results.} The learned encoder achieves lower action-probe error and higher policy performance than all three frozen alternatives on every benchmark (\Cref{tab:frozen_encoder}). This advantage also holds against the frozen ResNet-34 with the same architecture, supporting the benefit of learning the features used to construct latent actions.

\section{Separating delta observations from temporal context}
\label{sec:delta_context_appendix}

\method{} combines delta-observation inputs with a temporal context window. To isolate the effect of delta observations from that of temporal context, we vary the input (raw or delta) at the shortest window, $h=2$, and keep everything else fixed. At $h=2$, the IDM sees a single frame pair, with no temporal aggregation or autoregressive rollout. We report the downstream latent policy performance following \Cref{sec:latent_policy}, together with the baselines of \Cref{table:latent_policy_success}.

\begin{table}[H]
      \centering
      \small
      \setlength{\tabcolsep}{8pt}
      \begin{tabular}{l cccc}
      \toprule
      Method & Push-T & LIBERO 90/10 & MimicGen Stack & VizDoom \\
      \midrule
      \method{} (delta, $h=8$) & 0.56 & \textbf{0.84} & \textbf{0.90} & 0.98 \\
      \method{}, delta, $h=2$ & \textbf{0.59} & 0.82 & 0.85 & 0.99 \\
      \method{}, raw, $h=2$ & 0.09 & 0.38 & 0.20 & \textbf{1.00} \\
      \midrule
      DreamDojo & 0.57 & 0.71 & 0.82 & 0.96 \\
      villa-X & 0.51 & 0.70 & 0.55 & 0.98 \\
      DiLA & 0.45 & 0.61 & 0.75 & 0.96 \\ 
      CoMo & 0.17 & 0.23 & 0.74 & \textbf{1.00} \\
      Moto & 0.11 & 0.22 & 0.07 & 0.99 \\
      \bottomrule
      \end{tabular} 
      \caption{Latent policy performance ($\uparrow$) with raw or delta inputs at a single frame pair ($h=2$), compared with the full model and the baselines of \Cref{table:latent_policy_success}.} 
      \label{tab:delta_context}
\end{table}

\textbf{Results.} Delta observations provide the largest gains (\Cref{tab:delta_context}). With the same single frame pair, overall delta inputs substantially outperform raw inputs and baselines. Longer context improves on MimicGen Stack, and is roughly comparable in policy performance on the other environments.

\section{State information in the latent actions}
\label{sec:state_leakage_appendix}

We measure how much information about the ground-truth state the latent action $z$ carries, with and without delta-observation inputs.

\textbf{Setup.} We compare \method{} with the variant that feeds raw encoder features instead of their differences to the IDM (\emph{No delta-obs} in \Cref{tab:ablation}), at the same context window and with the same training recipe. For each model, we fit linear probes from latent actions to ground-truth states and report held-out R². Lower R² indicates less linearly decodable state information. We report mean $\pm$ std over three seeds.

\begin{table}[H]
    \centering
    \small
    \setlength{\tabcolsep}{10pt}
    \begin{tabular}{l cc}
    \toprule
    Environment & Raw inputs & Delta inputs (\method{}) \\
    \midrule
    Push-T & 0.59 $\pm$ 0.01 & \textbf{0.22 $\pm$ 0.01} \\
    LIBERO & 0.39 $\pm$ 0.03 & \textbf{0.21 $\pm$ 0.01} \\
    MimicGen Stack & 0.40 $\pm$ 0.00 & \textbf{0.20 $\pm$ 0.00} \\
    VizDoom & 0.55 $\pm$ 0.02 & 0.49 $\pm$ 0.05 \\
    \bottomrule
    \end{tabular}
    \caption{State prediction $R^2$ from linear probes on latent actions. Lower values indicate less linearly decodable state information.}
    \label{tab:state_leakage}
\end{table}

\textbf{Results.} Delta-observation inputs reduce linearly decodable state information in $z$ (\Cref{tab:state_leakage}) on the three manipulation benchmarks. The reduction on VizDoom is smaller.

\textbf{Future information.} The causal FDM does not by itself prevent shortcuts, because the bidirectional IDM can encode information about nearby future transitions in $z$. A causal IDM removes this path but degrades action representation performance (\Cref{tab:ablation}), so we keep the bidirectional IDM as an accuracy trade-off.

\section{Baseline details}
\label{sec:baseline_details_appendix}

\paragraph{LAPA~\citep{ye2024latent}.} LAPA learns discrete latent actions by training a VQ-VAE-style tokenizer on pairs of consecutive video frames. We use the post-quantization codebook entry, which is consumed by the downstream policy, as the latent action representation.

\paragraph{AdaWorld~\citep{gao2025adaworld}.} AdaWorld learns continuous latent actions with a VAE-style video autoencoder. A spatiotemporal encoder produces per-transition Gaussian latents that are used to reconstruct future frames. We use the encoder bottleneck as the latent action representation.

\paragraph{DreamDojo LAM~\citep{gao2026dreamdojo}.} DreamDojo learns latent actions as proxy actions for large-scale world-model pretraining from heterogeneous robot videos. We evaluate its LAM component, which follows a VAE-style spatiotemporal encoder-decoder design, and use its continuous bottleneck as the latent action representation.

\paragraph{Linear LAM~\citep{zhang2025latent}.} Linear LAM restricts the latent action to be a linear function of consecutive observation embeddings, $z = C\phi(o_t) + D\phi(o_{t+1})$, with a linear forward model predicting the next embedding. We use the resulting 128-dimensional transition representation as the latent action.

\paragraph{CoMo~\citep{yang2026learning}.}
CoMo learns continuous latent actions through an inverse-forward dynamics architecture without vector quantization, regularized by temporal contrastive learning. We use the output of the inverse dynamics model as the latent action representation.

\paragraph{DiLA~\citep{zhang2026dila}.}
DiLA learns continuous latent actions via a world model that disentangles dynamic structure from static visual content. We use the output of the inverse dynamics model as the latent action representation.

\paragraph{Moto~\citep{chen2025moto}.}
Moto learns a discrete latent motion tokenizer on consecutive video frames. We use the concatenated codebook embeddings as the latent action representation.

\paragraph{villa-X~\citep{chen2026villa}.}
villa-X learns quantized latent actions using a spatiotemporal inverse dynamics model. We evaluate its LAM component and use the pre-quantization latents as the latent action representation.

\section{Hyperparameters and implementation details}
\label{appdx:sec:hyperparams}

We provide implementation details for \textsc{Dola} and every baseline used in our experiments. All methods follow the benchmark-specific training and evaluation protocols described in Section~\ref{sec:experiments}, and all methods produce a $128$-dimensional latent action for the linear probe and downstream policy across all benchmarks. Method-specific quantities are reported per baseline below.

\subsection{Latent action model training}
\label{appdx:subsec:lam_training}

\subsubsection{\method{} (Ours)}
\label{appdx:subsec:lam_dola}

\method{} consists of a ResNet-34~\citep{he2016deep} visual encoder $f_\theta$, a bidirectional Transformer inverse-dynamics model that maps differences between visual embeddings to latent actions $z_t$, and a causal forward-dynamics Transformer. We jointly train a linear action head using the available ground-truth action supervision to align the latent space with the environment action space. The total loss is the sum of the forward-dynamics prediction loss, an off-diagonal covariance regularizer~\citep{bardes2021vicreg, cui2024dynamo} on the encoder features, and the action-head loss on the labeled subset. Hyperparameters are listed in \Cref{tab:dola_env,tab:dola_shared_hp}.

\begin{table}[htbp]
\centering
\caption{Environment-dependent hyperparameters for \textsc{Dola} pretraining.}
\label{tab:dola_env}
\small
\begin{tabular}{lcccc}
\toprule
& \textsc{Push-T} & \textsc{LIBERO 90/10} & \textsc{MimicGen} & \textsc{VizDoom} \\
\midrule
Encoder init       & Random       & Random       & Random     & Random   \\
Latent action dim  & $128$        & $128$        & $128$      & $128$    \\
SSL target         & MSE          & MSE          & MSE        & MSE      \\
Batch size         & $64$         & $64$         & $64$       & $64$     \\
Learning rate      & $1\mathrm{e}{-4}$    & $1\mathrm{e}{-4}$    & $1\mathrm{e}{-4}$  & $2\mathrm{e}{-4}$ \\
FDM depth / heads / width & $8$/$8$/$512$    & $8$/$8$/$512$    & $8$/$8$/$512$  & $6$/$6$/$120$ \\
FDM dropout        & $0$    & $0$    & $0$  & $0.3$                        \\
\bottomrule
\end{tabular}
\end{table}

\begin{table}[htbp]
\centering
\caption{Shared hyperparameters for \textsc{Dola} pretraining.}
\label{tab:dola_shared_hp}
\small
\begin{tabular}{ll}
\toprule
Optimizer / betas / clip          & AdamW / $(0.9, 0.999)$ / $0.5$ \\
IDM depth / heads / width         & $8$ / $8$ / $512$ \\
Covariance regularization coef.        & $0.01$ \\
Observation window $h$                 & $8$ \\
LR schedule                            & cosine + warmup \\
Number of epochs / warmup epochs       & $40$ / $5$ \\
Weight decay                           & $0$ \\
\bottomrule
\end{tabular}
\end{table}

\subsubsection{Linear LAM}
\label{appdx:subsec:lam_linear}

Linear LAM~\citep{zhang2025latent} does not have an official open-source implementation, so we re-implemented it directly from the paper. Following the paper's formulation, we use a bias-free linear IDM ($z = C\,\phi(o) + D\,\phi(o')$) and FDM ($\hat{\phi}(o') = A\,\phi(o) + B\,z$) over an ImageNet-initialized ResNet-34 feature $\phi(o)$ (with multi-view observations concatenated into a single feature vector), together with the linear auxiliary action head $\hat{a} = E z$ with split-aware loss weight $\lambda = |\mathcal{D}_a| / |\mathcal{D}|$ (\Cref{tab:linear_lam_shared}).

\begin{table}[htbp]
\centering
\caption{Shared hyperparameters for Linear LAM.}
\label{tab:linear_lam_shared}
\small
\begin{tabular}{ll}
\toprule
Encoder backbone                        & ResNet-34 \\
Latent action dim $d_z$                 & $128$ \\
Optimizer / LR / weight decay / betas   & AdamW / $1\mathrm{e}{-3}$ / $0$ / $(0.9, 0.999)$ \\
Gradient clip norm                      & $1.0$ \\
Number of epochs                        & $40$ \\
Frames per training sample / frame stride & $2$ / $1$ \\
\bottomrule
\end{tabular}
\end{table}

\subsubsection{LAPA}
\label{appdx:subsec:lam_lapa}

We use the official LAPA implementation (\url{https://github.com/LatentActionPretraining/LAPA}) from~\citet{ye2024latent} and adapt only the data loaders and probe head to match our protocol. The model is a ViViT-style spatiotemporal encoder--decoder with NSVQ~\citep{vali2022nsvq} codebook quantization, producing a length-$L_z$ sequence of discrete codes per transition; the latent action passed to the probe and downstream policy is the concatenated post-quantization codebook embedding, of dimension $L_z \cdot d_q = 4 \cdot 32 = 128$ across all environments (\Cref{tab:lapa_shared}).

\begin{table}[htbp]
\centering
\caption{Hyperparameters for LAPA across all four benchmarks.}
\label{tab:lapa_shared}
\small
\begin{tabular}{ll}
\toprule
Token dim $d$ / quant dim $d_q$            & $1024$ / $32$ \\
Codebook size                              & $8$ \\
Code sequence length $L_z$                 & $4$ \\
Patch size / image size                    & $32$ / $224$ \\
Spatial / temporal transformer depth       & $8$ / $8$ \\
Heads / per-head dim                       & $16$ / $64$ \\
Latent action dim ($L_z \cdot d_q$)        & $128$ \\
Optimizer / LR / weight decay / betas (LAM) & Adam / $1\mathrm{e}{-4}$ / $0$ / $(0.9, 0.99)$ \\
Pretraining-time action head optim / LR / wd / betas & AdamW / $1\mathrm{e}{-4}$ / $1\mathrm{e}{-6}$ / $(0.9, 0.999)$ \\
Gradient clip norm                         & $0.5$ \\
Batch size / frame offset                  & $64$ / $1$ \\
Number of epochs                           & $40$ \\
\bottomrule
\end{tabular}
\end{table}

\subsubsection{AdaWorld}
\label{appdx:subsec:lam_adaworld}

We use the official AdaWorld implementation (\url{https://github.com/Little-Podi/AdaWorld}) from~\citet{gao2025adaworld}, keeping the spatiotemporal transformer encoder--decoder and the KL-regularized continuous latent unchanged. The encoder produces one continuous latent per transition that is consumed directly as the $128$-dim latent action by the probe and the downstream policy (\Cref{tab:adaworld_shared}).

\begin{table}[H]
\centering
\caption{Hyperparameters for AdaWorld across all four benchmarks.}
\label{tab:adaworld_shared}
\small
\begin{tabular}{ll}
\toprule
Model dim                                  & $1024$ \\
Latent action dim                          & $128$ \\
Patch size                                 & $16$ \\
Encoder / decoder blocks                   & $16$ / $16$ \\
Number of heads                            & $16$ \\
KL coefficient $\beta$                     & $2\mathrm{e}{-4}$ \\
Optimizer / LR / weight decay / betas (LAM) & AdamW / $2.5\mathrm{e}{-5}$ / $1\mathrm{e}{-2}$ / $(0.9, 0.999)$ \\
Action head: hidden width / depth          & $64$ / $0$ \\
Action head optimizer / LR / weight decay  & AdamW / $1\mathrm{e}{-4}$ / $1\mathrm{e}{-6}$ \\
Gradient clip norm                         & $0.3$ \\
Number of epochs                           & $40$ \\
\bottomrule
\end{tabular}
\end{table}

\subsubsection{DreamDojo LAM}
\label{appdx:subsec:lam_dreamdojo}

We use the LAM component from the official DreamDojo release (\url{https://github.com/NVIDIA/DreamDojo}, \citealp{gao2026dreamdojo}), retaining the deeper ($24$-block) encoder--decoder transformer; the surrounding world-model is not used in our experiments. The continuous latent action is consumed directly as the $128$-dim interface to the probe and downstream policy (\Cref{tab:dreamdojo_shared}).

\begin{table}[H]
\centering
\caption{Hyperparameters for DreamDojo LAM across all four benchmarks.}
\label{tab:dreamdojo_shared}
\small
\begin{tabular}{ll}
\toprule
Model dim                                  & $1024$ \\
Latent action dim                          & $128$ \\
Patch size                                 & $16$ \\
Encoder / decoder blocks                   & $24$ / $24$ \\
Number of heads                            & $16$ \\
KL coefficient $\beta$                     & $1\mathrm{e}{-6}$ \\
LAM dropout                                & $0.0$ \\
Optimizer / LR / weight decay / betas (LAM) & AdamW / $2.5\mathrm{e}{-5}$ / $1\mathrm{e}{-2}$ / $(0.9, 0.999)$ \\
Action head: hidden width / depth          & $64$ / $0$ \\
Action head optimizer / LR / weight decay  & AdamW / $1\mathrm{e}{-4}$ / $1\mathrm{e}{-6}$ \\
Action loss weight                         & $1.0$ \\
frame stride                               & $1$ \\
Gradient clip norm                         & $0.3$ \\
Number of epochs                           & $40$ \\
\bottomrule
\end{tabular}
\end{table}

\subsection{Downstream latent policy}
\label{appdx:subsec:latent_policy}

For all methods, we train the same downstream behavior cloning policy directly in the learned latent action space. We infer latent actions $z_t$ using the frozen encoder and latent IDM, and refit the linear action head on the same ground-truth actions with ordinary least squares for downstream evaluation. We train a VQ-BeT policy~\citep{lee2024behavior} to predict the inferred latent actions for all baselines and \method{}, using identical hyperparameters across methods for each environment (\Cref{tab:latent_policy_env,tab:latent_policy_shared}).

\begin{table}[htbp]
\centering
\caption{Environment-dependent hyperparameters for the downstream VQ-BeT latent policy.}
\label{tab:latent_policy_env}
\small
\begin{tabular}{lccccccc}
\toprule
Environment & Obs win.\ & Act.\ chunk & Batch & Epochs & VQ batch & Trans.\ (L/H/D) \\
\midrule
\textsc{PushT}        & $5$  & $5$ & $512$ & $5000$ & $1024$ & $8$/$8$/$512$ \\
\textsc{LIBERO 90/10}  & $10$ & $1$ & $64$  & $5000$ & $2048$ & $6$/$6$/$120$ \\
\textsc{MimicGen}     & $5$  & $1$ & $256$ & $200$  & $1024$ & $8$/$8$/$512$ \\
\textsc{VizDoom}      & $5$  & $5$ & $512$ & $5000$ & $1024$ & $8$/$8$/$512$ \\
\bottomrule
\end{tabular}
\end{table}

\begin{table}[htbp]
\centering
\caption{Shared hyperparameters for the downstream VQ-BeT latent policy.}
\label{tab:latent_policy_shared}
\small
\begin{tabular}{ll}
\toprule
Optimizer                                & AdamW \\
Learning rate                            & $5.5\mathrm{e}{-5}$ \\
Weight decay                             & $2\mathrm{e}{-4}$ \\
Betas                                    & $(0.9, 0.999)$ \\
VQ-VAE latent dim                        & $512$ \\
VQ-VAE codebook size $n_\mathrm{embed}$  & $16$ \\
VQ-VAE residual groups                   & $2$ \\
VQ iterations                            & $1000$ (\textsc{PushT}, \textsc{MimicGen}, \textsc{VizDoom}) / $300$ (\textsc{LIBERO 90/10}) \\
Offset loss multiplier                   & $100$ (\textsc{LIBERO 90/10}) / $10$ (\textsc{PushT}, \textsc{MimicGen}, \textsc{VizDoom}) \\
Latent action input dim to BeT           & $128$ for all baselines and \method{} \\
\bottomrule
\end{tabular}
\end{table}

\subsection{Compute resources}
\label{appdx:subsec:compute}

All LAM pretraining and runs were conducted on NVIDIA H200 GPUs.

\section{Broader impact statement} 
\label{apndx:bimpact} 
This work studies how to learn latent action representations from video and limited action supervision. Such methods may help robots make better use of large video datasets while reducing the amount of action-labeled data needed for training. In the long term, better latent action representations could make robot learning more data-efficient, but deployment on physical systems should still involve careful testing, safety validation, and human oversight. 

\section{Reproducibility statement} 
\label{apndx:reproduce} 
To support reproducibility, we will release datasets and codebase for \method{}. We provide evaluation details and model hyperparameters in the appendix. All methods are compared with the same labeled-action budget and downstream evaluation pipeline.